# Supervised Machine Learning for Predicting Intimate Partner Violence from Population-Based Survey Data

Abiodun M. Ikotun[1,3*], Faustin Habyarimana[1*], Absalom E. Ezugwu[2*]

[1]School of Agriculture and Science, University of KwaZulu-Natal, King Edward Avenue, Pietermaritzburg Campus, Pietermaritzburg, 3201, KwaZulu-Natal, South Africa

[2]Unit for Data Science and Computing, North–West University, 11 Hoffman Street, Potchefstroom, 2520, North–West, South Africa

[3]School of Science and Engineering, Grace College, 1 Lancer Way Indiana, 46590, Winona Lake, USA

Authors email: Abiodun M. Ikotun (ikotunam@grace.edu); Faustin Habyarimana (HabyarimanaF@ukzn.ac.za); Absalom E. Ezugwu (Absalom.Ezugwu@nwu.ac.za);

*Corresponding authors' emails: (ikotunam@grace.edu HabyarimanaF@ukzn.ac.za; Absalom.ezuwu@nwu.ac.za )

## ABSTRACT

Intimate partner violence has been reported as the most pervasive form of gender-based violence, with profound health challenges for women. It is regarded as another systemic threat to women's safety and well-being that is severe and prevalent in every society, including Ghana. This study aims to develop a robust and interpretable machine learning pipeline for predicting Intimate Partner Violence (IPV) using demographic, socio-economic, and behavioural data. The study integrates advanced data preprocessing techniques, including MICE for imputing missing values and SMOTE for addressing class imbalance. Multiple classification models, such as Decision Tree, Random Forest, KNN, Logistic Regression, ANN, XGBoost, CatBoost, and LightGBM, were trained and optimized via GridSearchCV. Model evaluation was conducted using standard performance metrics and visual tools, including ROC curves and confusion matrices. To enhance transparency and trust, explainable AI tools (SHAP and LIME) were employed to identify key predictors of IPV, offering critical insights for targeted intervention and policy development. The study revealed that ensemble-based models, including XGBoost, LightGBM, Random Forest, and CatBoost, achieved the highest predictive accuracy (up to 73%) in identifying individuals at risk of Intimate Partner Violence (IPV). The SHAP and LIME explanations revealed that features such as IPV history, partner’s drinking habits, and decision-making autonomy were key predictors. These results confirm the effectiveness of combining predictive modelling with explainable AI in uncovering actionable insights for targeted interventions and policymaking institutions.

Keywords: Intimate partner violence; IPV; machine learning models; Ghana DHS 2022; violence against women; Socio-Ddemographic factors; gender-based violence; public health informatics

Abbreviations

| | |
|---|---|
| IPV: | Intimate partner violence |
| GBV: | Gender-based violence |
| ML: | Machine Learning |
| RF: | Random forest |
| KNN: | K-nearest neighbour |
| ANN: | Artificial Neural Network |
| LR: | Logistic Regression |
| CatBoost: | Categorical Boosting |
| XGBoost: | Extreme Gradient Boosting |
| LightGBM: | Light Gradient Boosting Machine |
| AUC: | Area Under the Curve |
| ROC: | Receiver operating characteristic |
| MICE: | Multivariate Imputation by Chained Equations |
| SMOTE: | Synthetic Minority Over-sampling Technique |
| LIME: | Local interpretable model-agnostic explanations |
| SHAP: | Shapley Additive exPlanations |

## Introduction

The violence perpetrated by an individual involved in intimate relationships with a partner is referred to as intimate partner violence (IPV), which is an everyday reality that cuts across all cultures, societies and countries [1,2]. It is the most pervasive form of gender-based violence (GBV), with profound health challenges for women [3,4]. Gender-based violence generally refers to violence directed at a person based on their gender or sex, which includes actions that inflict physical, mental, sexual or emotional suffering or harm [5,6]. The threats of violent actions, liberty deprivation and other coercion that subject the victim to fear and intimidation are also included in actions categorized as gender-based violence [5]. Intimate partner violence involves actions that result in psychological, physical or sexual harm within an intimate relationship, including psychological abuse, physical aggression, sexual coercion and other controlling behaviours [7].

Approximately 35% of women worldwide have experienced either physical and/or sexual intimate partner violence or non-partner sexual violence[8]. Almost 18% of girls and women aged 18- 49 years have experienced sexual or physical violence from their intimate partner [9]. According to a report on patriarchy and gender-inequitable attitudes as drivers of intimate partner violence against women in the central region of Ghana [10], over 33% of women have been abused in some form or another; 33% have suffered physical violence from their previous or current partners, as observed from a nationwide study carried out in Ghana on violence against women.

Violence against women has been accompanied by several consequences that affect both the physical and psychological well-being of the victims and sometimes result in the death of the victim. Loss of pregnancy through miscarriages and stillbirths, susceptibility to sexually transmitted diseases, acquisition of human immunodeficiency virus (HIV), mental and psychological trauma, unintended pregnancy, poor pregnancy outcomes and gynaecological morbidity are some of the consequences of IPV reported in the literature [4]. Several factors contribute to the likelihood of IPV, which can be grouped into four levels: individual, family and relationship, community, and societal [3].

The use of alcohol by the partner and fatherhood absenteeism or rejection are associated with individual-based causes. In contrast, male dominance, wealth control and decision making in the family are linked with family- and relationship-level-based factors [11]. At the community level, the lack of social support and isolation of women, with the legitimizing and condoning of men’s violence, increases the rate of occurrence. At the societal level, rigidity in the definition and enforcement of gender roles, which assigns toughness, male dominance and honour, is associated with masculinity. Women’s tolerance and acceptance of physical punishment by their male partner for settling interpersonal disputes contribute to the continual perpetration of this menace in society.

Violence against women in Ghana has been linked to several factors: the relative lack of material resources, which makes women dependent on their male partners, and the community norms of acceptance of violence and male dominance, which are supported by the cultural ideologies that place women as subordinates to their male counterparts [10]. Some women accept the occurrence of violence as a norm for several reasons: 19.8% of women justify the beating of a wife by their husband if the former fails to inform the husband when she is going out, and 19.9% find the beating of the wife acceptable if she refuses to have sex with the husband [12]. In Ghana, violence against women takes the form of physical violence, psychological violence, sexual violence, economic violence and harmful traditional practices perpetrated on children of the female gender and women [10]. These acts of violence have resulted in several mental, sexual, physical, and reproductive health challenges for women [13], with psychological abuse resulting in greater impacts that may require professional treatment than physical abuse.

Previous research employed regression analysis for identifying the factors associated with intimate partner violence; however, it is limited because the unspecified interrelationship across these factors cannot be capture[13]. Machine learning is a foundational pillar in modern research, which is essential in driving advancements across numerous domains [14, 68, 69, 70]. Machine learning techniques enable algorithms and systems to automatically learn from existing data, allowing them to make decisions without human intervention [15]. Moreover, machine learning techniques can assist in obtaining valuable results for regression and classification problems [16,17]. Furthermore, screening and early detection of intimate partner violence has been a challenge because of the reluctance of victims to disclose their experiences. Machine learning provides a platform for pattern clustering and identification of possible features of multidimensional data. Therefore, leveraging machine learning algorithms for intimate partner violence can assist in the early identification of violence [18].

This study presents the use of machine learning models[19] for predicting the occurrence of intimate partner violence in Ghanaian ever-married women, leveraging the recent data from the 2022 Ghanaian Demographic and Health Survey (GDHS). The machine learning models employed include random forest (RF), decision tree (DT), logistic regression, k-nearest neighbour (KNN), extreme gradient boosting (XGBoost), artificial neural network (ANN), LightGBM (LGBM) and categorical boosting (CatBoost). The different machine learning algorithms are run on the dataset, and their prediction performances are compared to find the best-performing model for the study. Investigations that utilize the listed machine learning algorithm for the most recent 2022 GDHS have not been reported in the literature. This study will benefit policymakers in the early detection of intimate partner violence so that it can be stopped, and assist Ghanaian women and future generations in a better world.

Few studies have reported intimate partner violence in Ghana, but few have reported the use of machine learning algorithms in similar works. A study by Sikweyiya et al. [10] investigated the perspective of men engaged in the use of violence against their female partners, exploring their view, gender norms, manhood and attitudes in driving the perpetrator of IPV against women in the Central Region of Ghana. Seventeen men who had self-reported IPV against their partners were interviewed for the investigation. The collected data were inductively analyzed via thematic analysis. Data analysis via a thematic approach relies on the researcher’s interpretation, which may introduce bias. The thematic analysis approach's grouping of data into themes has the risk of oversimplifying complex data, with the potential to lose significant meaning.

In another study, Tenkorang [20] explored the relationship between women’s autonomy and intimate partner violence in Ghana. The associations among three basic autonomy types, sexual autonomy, economic autonomy and family planning decision-making autonomy, were examined in relation to women’s experiences with sexual, economic, emotional, and physical violence. The investigation utilized 2017 data involving 2,289 women living in forty Ghana communities. A binary logic model with a multilevel framework was used to analyse the data because of its complexity and hierarchical nature. Another secondary analysis utilized linear regression techniques.

The past year and lifetime prevalence of intimate partner violence were evaluated by Ogum Alangea et al. [11], who also determined the factors associated with the past year’s sexual and physical intimate partner violence experience among women of childbearing age from four districts extracted from 40 localities in the Ghana Central Region. The baseline survey from which the data were gathered was conducted in 2016 by the Ghana Statistical Service and included two thousand completed interviews consisting of only adult women, of whom 1,877 were partnered in the past 12 months. Comparisons of the continuous and categorical features of the respondents were conducted via *t*-tests and chi-square tests. In contrast, separate logistic regressions were used to examine the relationships between the primary outcome variable and the various respondent characteristics.

Tenkorang & Owusu [21] examined the association between the experience of family violence in childhood by women and their later perpetration or victimization of intimate partner violence. Their research was conducted via retrospective data involving 2,289 ever-married women in Ghana aged 18 years and above, collected in 2017. In [22], the effects of cultural factors and resources, especially the female gender, on the attitudes of Africans toward the acceptability of wife-gendered violence were explored. They drew on national data from Ghana's demographic and health survey collected in 2003, consisting of 5,015 randomly selected women aged 15- 49 years. Their study utilized results from 2133 married couples that were separately interviewed. They employed logistic regression models in the analysis of the data to determine the role of economic resources, decision-making context and cultural as well as other demographic factors in intimate partner violence.

Research on intimate partner violence reported by Tenkorang [23] investigated the possibility of unwanted pregnancy and pregnancy loss due to community and individual-level intimate partner violence. The research was conducted with nationally representative cross-sectional data from Ghana, involving 2289 ever-married women aged 18 years and above. Hierarchical linear (multilevel modelling) was used to analyze the data to determine the contributions of community and individual-level factors to the study outcome. The bivariate and multivariate models were estimated with odds ratios for the dependent variables, with the bivariate handling of the IPV’s gross effect on the dependent variable, and the adjusted or net effects were examined via the multivariate models.

The influence of kinship on intimate partner violence in Ghana was examined by Sedziafa et al. [24]. The study was conducted on thirty women aged 18 years and above from two districts in the Eastern Region of Ghana who were identified with both matrilineal and patrilineal descent systems. The data were analyzed via the general inductive approach to condense the data into summary formats and establish links between the research objectives and the summarized textual data. Socio-economic inequalities in intimate partner violence justification among women in Ghana were reported by Adu [25]. Binary logistic regression analysis was conducted using data from the 2014 Ghana Demographic and Health Survey, comprising a sample of 9,267 women aged 15 to 49 years.

The correlates of intimate partner violence in Ghana were identified based on socio-demographic factors associated with male-perpetrated physical, sexual, and psychological violence, using data from 443 outpatient women across six district hospitals in the country [26]. Frequency distribution, bivariate chi-square and multivariate logistic regression were utilized to analyze the data via the Statistical Package for Social Science (SPSS) version 20.

To the best of our knowledge, most studies on intimate partner violence in Ghana have not employed machine learning models for data analysis. More so, intimate partner violence remains a pervasive public health challenge, particularly in developing regions where socio-cultural and economic vulnerabilities exacerbate its prevalence. Despite increased awareness and advocacy, effective prediction and early detection mechanisms are still limited. With the growing availability of socio-demographic and behavioral data, machine learning (ML) provides a transformative opportunity to predict IPV risk, uncover hidden patterns, and support proactive interventions.

This study aims to bridge the gap between raw data and actionable insights by developing a comprehensive, transparent, and scalable ML-based predictive system. It combines modern techniques in data preprocessing, class balancing, model optimization, and explainable AI to ensure that the predictions are accurate, interpretable, and ethically sound. Similarly, the implemented model is suitable for application in resource-constrained regions or settings like Ghana, where policy-oriented tools for addressing IPV are critically needed. In light of the need to harness data-driven methods for understanding and combating IPV, this research is designed with the following objectives, outlining the methodological and analytical framework that guided the entire investigation:

i. To build a robust machine learning pipeline that can predict the likelihood of IPV based on demographic, socio-economic, and behavioral features.

ii. To train and compare multiple machine learning models (Decision Tree, Random Forest, KNN, Logistic Regression, ANN, XGBoost, CatBoost, LightGBM) for IPV prediction.

iii. To evaluate the proposed models comprehensively using classification metrics such as accuracy, precision, recall, F1-score, ROC curves, and confusion matrices.

iv. To interpret model predictions using Explainable AI tools like SHAP and LIME, enhancing transparency and trust in the results.

v. To identify the most influential features contributing to IPV prediction, thereby offering insights for targeted intervention and policymaking.

## Methodology

It is noteworthy that previous research on IPV in Ghana has predominantly relied on traditional statistical methods, such as logistic regression and thematic analysis, to identify associated factors [16, 20-26]. While these studies have provided valuable insights into socio-demographic correlates, they are inherently limited in their ability to capture complex, non-linear interactions between predictors and to generate individualized risk predictions. Furthermore, relying on researcher interpretation in qualitative approaches or predefined linear relationships in regression models can overlook subtle yet critical patterns within multidimensional data. This study identified a significant methodological gap, which includes the underutilization of advanced, automated ML techniques for predictive modeling of IPV in the Ghanaian context, particularly with the most recent nationally representative data.

This study introduced a comprehensive machine learning pipeline explicitly designed to predict IPV to bridge this gap. The research was conceived to move beyond identifying associations towards building a robust predictive system that could handle the complexities of real-world survey data. This involved addressing specific analytical challenges often missing in prior work, including sophisticated handling of missing data via MICE, correcting for class imbalance with SMOTE, and a rigorous comparison of both traditional and state-of-the-art ensemble algorithms. Crucially, the study integrated explainable AI tools like SHAP and LIME to address the "black box" nature of complex ML models, thereby enhancing the transparency and actionable interpretability of the predictions for decision makers. Therefore, this research fills a critical void by demonstrating the superior predictive capability of ML for IPV risk stratification in Ghana and providing an interpretable framework that translates data-driven insights into potential levers for targeted intervention.

This study is primarily focused on the exploration of different machine learning models for the prediction of intimate partner violence in Ghana. The study began with the collection and preprocessing of the identified datasets. We conducted exploratory data analysis to reveal the correlation between the features in the datasets. This revealed the societal norms and behavioural patterns that support the occurrence of intimate partner violence. Furthermore, eight predictive models were developed to investigate the effects of intimate partner violence on female gender. The models were evaluated, and their performances were assessed to determine the best model. The conceptual framework for the study is presented in Figure 1.

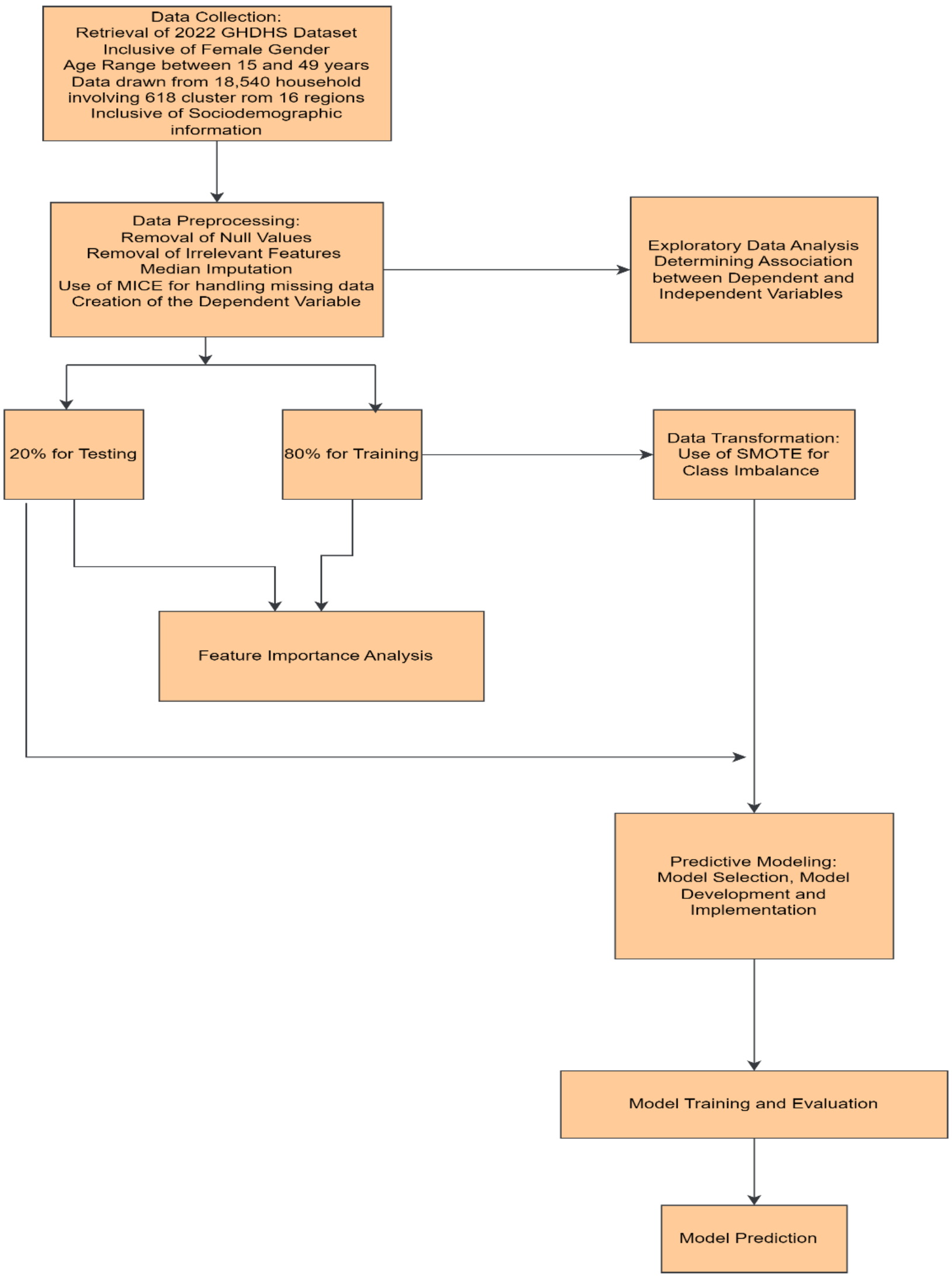

Figure 1. Conceptual Framework for the Prediction of Intimate Partner Violence in Ghana Using ML Models.

This study utilized data from the 2022 Ghana Demographic and Health Survey (GHDHS) conducted by the Ghana Statistical Service (GSS) in collaboration with the Ministry of Health/Ghana Health Service (MoH/GHS) and other stakeholders funded by the United States Agency for International Development (USAID) and other partners. The national representative surveys from the DHS provide health, nutrition, and population data. This survey is the seventh in a series of demographic and health surveys conducted in Ghana. It was conducted from $17^{th}$ October 2022 to 14th January 2023. The survey provides up-to-date estimates of basic demographic and health indicators for the representative population in Ghana.

The 2022 GHDHS datasets contain the national estimates of demographic and health indicators for females between the ages of 15 and 49 years collected from a nationally representative sample of approximately 18,540 households from 618 clusters within the sixteen regions in Ghana. Among the participants interviewed, 15,014 were women aged between 15 and 49. The 2022 Ghana Demographic and Health Survey (GHDHS) sampling procedure employed a stratified two-stage cluster sampling approach, covering both urban and rural areas at the national level and within each of the sixteen regions.

In the first stage, 618 clusters were selected from the sampling frame using a probability proportional to size strategy, stratified by urban and rural areas within each region. Equal-probability systematic random sampling was then applied to select the targeted clusters. In the second stage, a household listing and map updating exercise was conducted for each selected cluster to create a sampling frame from which households were systematically selected.

The 2022 GHDHS uses four questionnaires, including the Women’s Questionnaire. The optional module on domestic violence was incorporated into the Women’s questionnaire, which subsequently provided relevant data for our study. The IPV is taken as the dependent variable, which indicates whether the respondent has ever had any form of emotional, physical or sexual abuse. The dependent variable was binary, categorized as "Yes" or "No": "Yes" indicated that the respondent affirmed experiencing any form of abuse, while "No" indicated otherwise.

The respondents’ socio-demographic information was used as the independent variable. These variables include the respondent’s age group (15–19, 20–24, 25–29, 30–34, 35–39, 40–44, 45–49), residence (urban or rural), respondent’s educational level (no education, primary, secondary or higher), religion (Christian, Muslim, traditional, no religion), the respondent’s partner’s educational level (no education, primary, secondary, higher), the respondent’s working status, ethnicity (Akan, Ga/Dangme, Ewe. Guan, Mole-Dagbani, Grusi, Guma, Mande, Other), Region (Western, Central, Greater Accra, Volta, Eastern, Ashanti, Western North, Ahafo, Bono), Contraceptive use, Household wealth index (Highest, Fourth, Middle, Second, and Lowest), Respondents’ alcohol and drug usage, History of spousal abuse, Decision-making independence status (Visitation, Household purchase, Personal health care) and Property ownership.

The features included in the dataset for IPV prediction are presented in Table 1. Most of the features are categorical except for the sex of the household head and the respondent’s history of spousal abuse.

Table 1. Dataset feature description

| **Features** | **Variable Type** | **Description** |
| --- | --- | --- |
| Residence | Categorical | Category of Residential location, either Urban or Rural |

| **Features** | **Variable Type** | **Description** |
| --- | --- | --- |
| Educational Level | Categorical | Level of educational attainment of the respondent: either primary, secondary, higher or no education |
| Religion | Categorical | The type of religion the respondent identified with |
| Ethnicity | Categorical | The ethnic group of a respondent |
| Contraceptive Use | Categorical | Respondent’s current use of contraceptive method |
| Region | Categorical | The region where the respondent lives |
| Wealth Index | Categorical | The wealth quintile a respondent belongs to, from highest to lowest |
| Partner's Educational | Categorical | Level of educational attainment of the respondent’s partner: either primary, secondary, higher or no education |
| Partner's drinking habit | Categorical | The drinking habit of the respondent’s partner |
| Respondent decides her health care | Categorical | Respondent’s autonomous decision on personal health care |
| Respondent decides on a large household purchase | Categorical | Respondent’s autonomous decision on the purchase of large household items |
| Respondent decides on whom to visit | Categorical | Respondent’s autonomous decision on visitation |
| Respondent owns a house | Categorical | Respondent owns a house singly or jointly with a partner |
| Respondent earns more than Partner | Categorical | Respondent’s earnings are more than the partner's |
| Sex of household head | Binary | The gender of the household head |
| Respondent Age Group | Categorical | The age group a respondent belongs to. |
| History of spousal abuse of the respondent's mother | Binary | If the respondent’s mother has a history of spousal abuse |

From the dataset, a total of 4919 cases were recorded as ever having an intimate partner, with 3140 (63.8%) of them reporting never experiencing intimate partner violence. In contrast, the remaining 1779 (36.2%) cases affirmed that they were involved in intimate partner violence. Figure 2 presents a bar chart showing the number of respondents who had ever experienced intimate partner violence and those who had not.

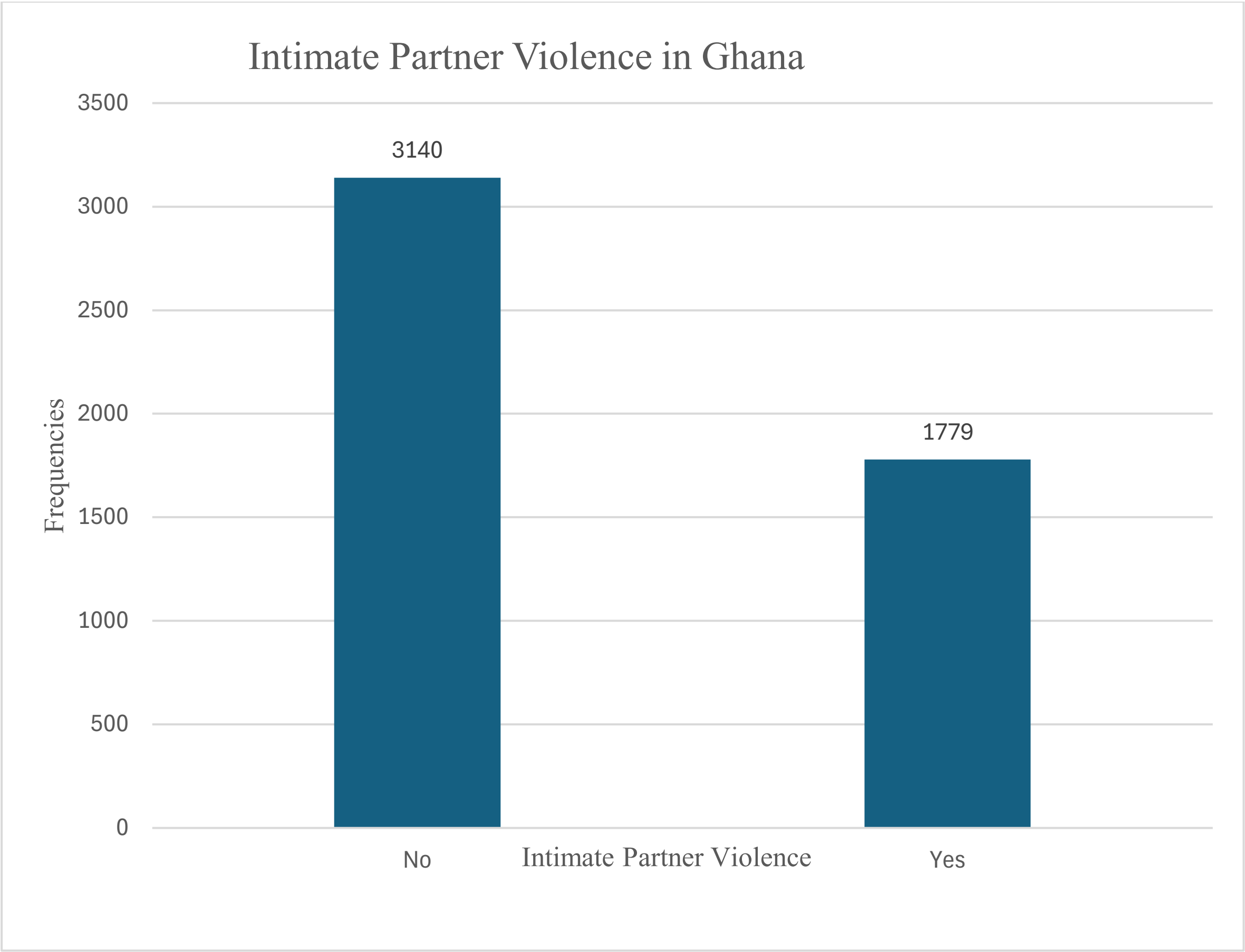

Figure 2: Bar chart of the dependent variables (intimate partner violence)

The difference between the two classes of respondents reflects class imbalance, indicating the need to perform a class balancing operation to avoid overprediction of the majority class during predictive modelling, which subsequently results in ineffective identification of abuse cases. The Synthetic Minority Over-sampling Technique (SMOTE [27]) was adopted to solve the dataset's imbalance problem. The SMOTE technique augmented the existing minority class by generating synthetic examples for the minority class by interpolating between the existing minority class instances and their nearest neighbour.

The experiment was performed on a 2.80 GHz Intel Core™ i7-1165G7 processor with a memory size of 8 GB running on a Windows 11 operating system. Spyder 6 (Anaconda distribution) with Python 3.11.5 provided the programming environment for the experiment, and the key libraries included NumPy and Pandas, which assisted with the numerical computations; Matplotlib and Seaborn served as tools for data visualization; and Scikit-learn provided support for data processing, evaluation of the models and metric analysis.

## Data Preprocessing

Prior to model development, a structured data preprocessing pipeline was implemented to ensure data quality, enhance learning performance, and facilitate meaningful evaluation. Incomplete feature values were addressed using the Multivariate Imputation by Chained Equations (MICE) method. MICE operate by iteratively modelling each variable with missing entries as a function of other variables in the dataset. This approach preserves the multivariate structure of the data and reduces the bias that univariate or mean imputation techniques may introduce. The imputation process was executed with a maximum of 10 iterations and a fixed random seed to ensure reproducibility.

To address the significant class imbalance in the target variable, the Synthetic Minority Over-sampling Technique (SMOTE) was applied. SMOTE generates synthetic instances of the minority class based on nearest-neighbour interpolation, thereby improving the representation of rare events and mitigating the tendency of classifiers to favour the majority class. Following imputation and balancing, the dataset was split into training and testing subsets using an 80/20 ratio. Stratified random sampling was used to preserve the original class distribution, where applicable. This step was crucial for assessing the generalizability of the models on unseen data:

Given the sensitivity of distance-based and gradient-based algorithms to feature scaling, all numerical variables were standardized using Z-score normalization. The StandardScaler was fit on the training data and applied consistently to the training and testing sets to avoid data leakage.

## Machine Learning Modelling

Eight different models were fitted via the training data. The models were tuned via a grid search to find the ideal hyperparameters. After the optimal model was created, the training set was subjected to a fitting process via the optimum model. The independent test set was then used to evaluate the performance of the models. The outcome highlights the predictability of the models for intimate partner violence classification. The accuracy of each of the models was assessed to forecast the incidence of intimate partner violence.

The machine learning models[19] used in the study include decision tree (DT), categorical boosting (CatBoost), k-nearest neighbour (KNN), artificial neural network (ANN), LightGBM (LGBM), random forest (RF), logistic regression, and extreme gradient boosting (XGBoost). The decision tree is a classic supervised learning model commonly used to solve classification and regression problems. It uses a graph structure as a tree with roots, internal nodes, and leaf nodes. The root forms the starting point of the decision tree, and each of the tree’s internal nodes represents a test on an attribute or subset of attributes [28]. The test outcome is represented by each branch from the node, and the leaf node is a final node representing a class label.

The decision tree machine learning algorithm computes a sequence of branch choices using the labelled examples to build the classifier. The decision tree machine learning algorithm aims to create a training model that can be used in predicting the value or class for a target variable based on the learned simple decision rule inferred from prior training by training data [29]. Its usage assists in making choices among several alternatives [30]. The decision tree machine learning algorithm recursively splits the dataset based on impurity reduction. Purity can be described by the entropy [31] given in equation (1):

$$Entropy = -\sum_{i=1}^{k} q_i \, log_2(q_i) \tag{1}$$

where:

$k$ - number of different classifications or classifications
$q_i$ - proportion (probability) of observations belonging to class $i$

The Gini index [32] is shown in equation (2):

$$GI = 1 - \sum_{i=1}^{k} q_i^2 \tag{2}$$

or by the gain ratio [33] shown in equation (3):

$$GR(A) = \frac{IG(A)}{SI(A)} \tag{3}$$

Where the information gain $IG(A)$ is represented as:

$$IG(A) = H(C) - H(C \mid A) \tag{4}$$

and the class entropy is computed as follows:

$$H(C) = -\sum_{i=1}^{k} q_i \, log_2(q_i) \tag{5}$$

and The conditional entropy is given by:

$$H(C \mid A) = -\sum_{j=1}^{a} q(a_j) \sum_{i=1}^{k} q(c_i \mid a_j) \, log_2 q(c_i \mid a_j) \tag{6}$$

and split information $SI(A)$ is represented as follows:

$$SI(A) = -\sum_{j=1}^{a} q(a_j) log_2 \left(q(a_j)\right) \tag{7}$$

To predict a class label, the sequence starts from the root of the tree, which compares the root attribute value with the record’s attribute. The branch that corresponds to the record value is followed to move to the next node, and this process is repeated until the leaf node is reached, which determines the label for the record. In this work, the decision tree is used to analyze the data related to the violent partner of the intimate partner to extract useful patterns and relationships for prediction. The Scikit-learn Python package for decision tree classifiers is used for this experimentation [34]. The control parameters for the DT model used in this experiment are presented in Table 2.

The CatBoost (categorical boosting) machine learning model is a gradient boosting implementation that uses binary decision trees as base predictors [35]. It is one of the most recent boosting algorithms with a function similar to the gradient and XGBoost methods with advanced features that ensure its accuracy, speed and dependability [36].

It uses ordered boosting, where models are trained on an ordered permutation of the dataset to avoid overfitting due to prediction shift problems. The CatBoost model grows symmetric, balanced trees where each split at the same depth applies to the same feature. The prediction process is sped up by this structure, thus improving generalization. It is mainly used for regression and classification tasks across various domains, including e-commerce, healthcare, and finance. The mathematical representation of the Catboost objective function [37] is given in equation (9):

$$Obj^{(t)} = \sum_{i=1}^{n} L\left(y_i, \hat{y}_i^{(t-1)} + f_t(x_i)\right) + \Omega(f_i) \tag{9}$$

where:

$Obj^{(t)}$ - Objective function at iteration $t$ to be minimized,
$L(\cdot)$ - loss functions measuring prediction error,
$y_i$ - actual target value,
$\hat{y}_i^{(t-1)}$ - prediction from the previous boosting iteration,
$f_t(x_i)$ - prediction produced by the current tree,
$\Omega(f_t)$ - regularization term controlling model complexity,

The regularization term is defined as:

$$\Omega(f_t) = \gamma T + \frac{1}{2} \lambda \|w\|^2 \tag{10}$$

where
$T$ – number of leaves in the tree,
$w$ – vector of leave weights,
$\gamma$ – complexity penalty parameter,
$\lambda$ – $L_2$ regularization coefficient.

Compared with the conventional method of one-hot encoding, CatBoost manages categorical data via a novel technique for encoding categorical features, simplifying data preprocessing. This ensures faster training and more accurate models [35,38,39]. Table 2 presents control parameters for the Catboost model.

The K-nearest neighbour is a simple, straightforward machine learning model widely used for regression and classification purposes. New data points are classified based on their proximity to existing labelled data in the feature space. It creates a collection of vectors based on the mapping of test data and historical data [40]. During the classification process, the KNN selects the class with the majority among the K-closest neighbours as the predicted class for the new data point. During regression analysis, KNN computes the mean or weighted mean of the K-closest neighbours as the predicted values for the new data point. It then uses an appropriate similarity measure based on a distance calculation to make a choice.

The Euclidean distance measure is used mostly for continuous data, the Manhattan distance is employed for high-dimensional spaces with features on different scales, the Minkowski distance is considered a generalized metric, and the other two are exceptional cases. No prior function or model is built when using KNN. However, it selects K records from the training data closest to the test data and assigns the class label of the majority vote from the chosen K records. The Euclidean distance function [37] employed in KNN is presented in equation (10):

$$d(a,b) = \sqrt{\sum_{i=1}^{k}(a_i - b_i)^2} \tag{10}$$

where
$d(a,b)$ - Euclidian distance between two data points $a$ and $b$,
$a_i$ and $b_i$ - the $i^{th}$ feature values of data pints $a$ and $b$ respectively,
k - the number of features or dimensions.

The basic steps involved are presented below:

Step 1: Choose the value of K.
Step 2: Calculate the distance via an appropriate distance measure.
Step 3: Identify the nearest neighbours based on the distance calculation obtained from Step 2.
Step 4: Assign the class with the most common among the K-neighbours.

The KNN is usually called a lazy learner because there is no training phase. It relies solely on the data to make predictions. It is versatile and performs well when classes are well separated in feature space. It is suitable for small- to medium-sized datasets [41–43]. The control parameters for the KNN model for this experiment are presented in Table 2.

An artificial neural network is a machine learning model inspired by the structure and function of the biological neural network of the human brain [35,44–47]. Like the interconnectivity of neurons in the human brain, the ANN is made up of an input layer of neurons (units or nodes) with one or more hidden layers of neurons and a final layer of output neurons. In an ANN, an adaptive system is created to learn from mistakes and improve continuously. They can learn and model relationships between nonlinear and complex input and output data. The mathematical representation of a neuron is presented in equation (11):

$$a = f\left(\sum_{s=1}^{n} w_s b_s) + c\right) \tag{11}$$

where:
$a$ - the output value of the neuron,
$b_s$ - the input value where $s$ moves from $1$ to $n$,
$w_s$ - the weight value where $s$ moves from $1$ to $n$,
$c$ - the bias term,
$f(\cdot)$ - activation function (sigmoid function),
$n$ - number of input features.

The ANN emulates the procedure involved in processing information and the distributed communication nodes of the biological nervous system[47,48]. The ANN, through the workings of the interconnected layers, learns patterns in data by adjusting weights associated with the connections between the nodes based on an activation function. The activation function introduces nonlinearity to the network, enabling it to learn complex patterns. ANNs employ the gradient descent optimization to update weights iteratively to minimize the loss or error function. It also performs backpropagation to compute the gradient of the loss function with respect to each weight to propagate errors backwards from the output to the input. Table 2 presents the control parameters for the ANN model used in this experiment.

Light gradient boosting is a fast, efficient, high-performing algorithm developed by Microsoft for managing large datasets. It is modeled on the decision tree approach for memory efficiency and speed. The parallel voting decision tree idea uses a histogram-based technique with combined advanced network connectivity to maximize parallel learning for memory reduction and speed training [49].

The LightGBM also adopts leafwise growth, whereby the leaf with the highest gain is selected for splitting, unlike the traditional boosting algorithm, which grows trees level by level. A growing tree leaf prioritizes the most important splits, leading to higher accuracy. At each iteration, the training data is split into different machines, and a local voting exercise is performed to select the top k attributes, and a global voting is used to collect the top 2k attributes. The LightGBM uses decision trees to build additive models to minimize the loss function. The mathematical representation of the LightGBM model prediction is given in equation (12).

$$a = L_N(b) = \sum_{n=1}^{N} \eta f_n(b) \tag{12}$$

where:
$a$ - the output predicted,
$L_N(b)$ - the final model after $N$ boosting iterations,
$f_n(b)$ - decision tree at the $n$-th iteration,
$\eta$ - the learning rate controlling the contribution of each tree to avoid overfitting.

The LightGBM is characterized by high speed and low memory consumption. It can efficiently process large datasets with a substantial number of features. This method yields better accuracy because of the leafwise growth strategy, and it is equipped with functionality for automatically handling missing values. The control parameters for the LightGBM model used in this experiment are presented in Table 2.

Logistic regression is a machine learning model that transforms input values into probabilities via the sigmoid function. It is a statistical technique mostly used for binary classification. It predicts the probability of an event occurring with two outcomes. Table 2 presents the control parameters for the RF model. The mathematical representation of the logistic regression model is presented in equation (13).

$$P(r = 1) = \frac{1}{1 + e^{-(a_0 + \sum_{i=1}^{p} \alpha_i q_i)}} \tag{13}$$

where:
$P(r = 1)$ - probability of a positive outcome,
$a_0$ - intercept,
$a_i$ - the coefficient associated with the predictor variable $q_i$,
$\alpha_i$ - coefficient (weights) of the $i^{th}$ feature,
$p$ - number of predictor variables.

The Random Forest combines many tree-structured classifiers [50] for overall performance improvement of the prediction task. Combining multiple base methods in this way is called the ensemble method. The results from the collection (ensemble) of multiple decision trees are subsequently averaged to better generalize the result and reduce the risk of overfitting, which is common with a single decision tree.

The RF employs the bootstrapping technique during the training phase to create different subsets of the data via random sampling with replacement. The bootstrapping technique ensures that each tree is trained via a unique subset, thereby introducing diversity. The random forest considers only a random subset of features at each tree split to reduce the correlation between trees and improve performance.

For the classification task, the RF algorithm constructs multiple decision trees using different subsets of the data and features. Each tree is trained independently and grown to its full depth without pruning. The final prediction is determined by a majority vote across all the individual tree predictions. RF is well-suited for handling missing values and does not require feature scaling. The mathematical representation of the RF model [37] is presented in equation (14). Table 2 presents the control parameters for the RF.

$$\hat{y} = mode\{T_1(x), T_2(x), \ldots, T_m(x)\} \tag{14}$$

where
$\hat{y}$ - predicted output,
$T_i(x)$ - output of the $i^{th}$ tree,
$m$ - number of trees in the forest.

XGBoost is an ensemble learning technique that combines multiple weak learners to build learning models. It is a scalable implementation of gradient boosting that is efficient and popular for machine learning applications in real-world problems because of its speed, flexibility, and accuracy. XGBoost builds multiple decision trees so that each tree corrects the error of the previous trees. The objective is to minimize a loss function by iteratively adding decision trees, each aimed at correcting the residual errors of the previous model. The mathematical function [37] used in XGBoost is presented in equation (15).

$$\hat{y} = \sum_{k=1}^{K} f_k(x_i), \qquad f_k \in \mathcal{F} \tag{15}$$

where:
$\hat{y}$ - final prediction for the $i$-th instance,
$f_k(x_i)$ - prediction of $k^{th}$ decision tree,
$x_i$ - input features for the $i$-th instance,
$K$ - total number of trees in the ensemble,
$\phi(x_i)$ - final prediction
$\mathcal{F}$- space of regression trees.

XGBoost uses advanced techniques for efficiently managing sparse data; it utilizes regularization for overfitting reduction and parallelized tree building, thus optimizing its speed and accuracy. The control parameters for the XGBoost are presented in Table 2.

Table 2: The Models’ basic control parameters for IPV prediction.

| Parameters | DT | CatBoost | KNN | ANN | LightGBM | LR | RF | XGBoost |
|---|---|---|---|---|---|---|---|---|
| Number of Neighbours | | | 3 | | | | | |
| Weights | | | distance | | | | | |
| Activation | | | | Tanh | | | | |

| | | | | | | | |
|---|---|---|---|---|---|---|---|
| Alpha | | | 0.0001 | | | | |
| Epoch | | | 100, 50 | | | | |
| Optimizers | | | Adam | | | | |
| Learning rate | | 0.1 | | 0.1 | | | 0.1 |
| Max_depth | None | | | 10 | | 20 | 6 |
| n_estimator | | | | 50 | | 200 | 100 |
| C | | | | | 0.01 | | |
| Solver | | | | | lbfgs | | |
| Minimum sample split | 2 | | | | | 2 | |
| Depth | | 8 | | | | | |
| Iterations | | 200 | | | | | |
| Criterion | gini | | | | | | |

## Results and Discussion

The demographic factors associated with IPV in Ghana are presented in Table 3. A total of 36.2% of the ever-married women, or those who had ever had an intimate partner, experienced IPV in Ghana. The likelihood of experiencing intimate partner violence is slightly greater among rural dwellers (38.7%) than among those living in urban centres. Women with primary-level education (44.9%) who belong to the traditional religion (44.7%) and those with no religion (50.0%) from the Guan (43.2%) and other ethnicities (43.8%) mostly from the Central Region (44.0%) in Ghana and belonging to the second wealth index (40.8%) whose partner has primary education (53.5%) have a greater risk of being a victim of intimate partner violence.

Moreover, middle-aged women (between 40 and 44 (45.4%) and 45 and 49 (45.1%)), who earn more than their partner (45.2%) and who have a history of spousal abuse (52.3%) and who mostly own a house (either alone (48.3%) or jointly (63.6%)), are more likely to experience intimate partner violence. Women whose partners are often drunk (73.6%) have the highest risk of experiencing intimate partner violence.

Working women (37.4%) who are solely responsible for decisions related to their health care (41.5%), who purchase large household items (39.6%) and who visit (44.6%) have an increased risk of experiencing violence from their intimate partner. There is a meaningful relationship between the incidence of intimate partner violence and covariates that reflect women exercising autonomy in decision making.

Table 3: Demographic factors associated with intimate partner violence in Ghana

| **Features** | **Categories** | **Intimate Partner Violence** | | | |
|---|---|---|---|---|---|
| | | No | % | Yes | % |
| | | N = 3140 | 63.8 | N =1779 | 36.2 |
| Residence | Urban | 1823 | 65.8 | 948 | 34.2 |

| **Features** | **Categories** | **Intimate Partner Violence** | | | |
| --- | --- | --- | --- | --- | --- |
| | Rural | 1317 | 61.3 | 831 | 38.7 |
| Educational Level | No Education | 529 | 57.9 | 385 | 42.1 |
| | Primary | 383 | 55.1 | 313 | 50.0 |
| | Secondary | 1827 | 65.5 | 962 | 34.5 |
| | Higher | 401 | 77.0 | 120 | 23.0 |
| Religion | Christian | 2416 | 63.4 | 1394 | 36.6 |
| | Muslim | 628 | 67.8 | 298 | 32.2 |
| | Traditional | 47 | 55.3 | 38 | 44.7 |
| | No Religion | 49 | 50.0 | 49 | 50.0 |
| Ethnicity | Akan | 1492 | 64.6 | 819 | 35.4 |
| | Ga/Dangme | 204 | 64.2 | 114 | 35.8 |
| | Ewe | 332 | 59.1 | 230 | 40.9 |
| | Guan | 84 | 56.8 | 64 | 43.2 |
| | Mole-Dagbani | 597 | 65.9 | 309 | 34.1 |
| | Grusi | 103 | 66.0 | 53 | 34.0 |
| | Guma | 209 | 60.6 | 136 | 39.3 |
| | Mande | 100 | 71.4 | 40 | 28.6 |
| | Other | 18 | 56.3 | 14 | 43.8 |
| Contraceptive Use | 0 | 2029 | 66.1 | 1042 | 33.9 |
| | 1 | 113 | 63.8 | 64 | 36.2 |
| | 2 | 21 | 55.3 | 17 | 44.17 |
| | 3 | 168 | 51.9 | 156 | 48.1 |
| | 5 | 106 | 69.7 | 46 | 30.3 |
| Region | Western | 190 | 59.9 | 127 | 40.1 |
| | Central | 312 | 56.0 | 245 | 44.0 |
| | Greater Accra | 522 | 66.5 | 263 | 33.5 |
| | Volta | 127 | 56.4 | 98 | 43.6 |
| | Eastern | 265 | 65.8 | 138 | 34.2 |
| | Ashanti | 656 | 66.5 | 330 | 33.5 |

| **Features** | **Categories** | **Intimate Partner Violence** | | | |
| --- | --- | --- | --- | --- | --- |
| | Western North | 89 | 69.5 | 39 | 30.5 |
| | Ahafo | 59 | 56.2 | 46 | 43.8 |
| | Bono | 920 | 65.1 | 493 | 34.9 |
| Wealth Index | Lowest | 479 | 60.2 | 317 | 39.8 |
| | Second | 525 | 59.2 | 362 | 40.8 |
| | Middle | 596 | 60.6 | 387 | 39.4 |
| | Fourth | 770 | 66.5 | 388 | 33.5 |
| | Highest | 770 | 70.3 | 325 | 29.7 |
| Partner's Educational | No Education | 410 | 59.4 | 280 | 40.6 |
| | Primary | 138 | 46.5 | 159 | 53.5 |
| | Secondary | 1151 | 65.7 | 601 | 34.3 |
| | Higher | 359 | 74.5 | 123 | 25.5 |
| | Not Known | 19 | 51.4 | 18 | 48.6 |
| | Null | 1062 | 64.0 | 598 | 36.0 |
| Partner's drinking habit | No | 2441 | 70.8 | 1006 | 29.2 |
| | Never Drunk | 143 | 54.4 | 120 | 45.6 |
| | Sometimes Drunk | 471 | 53.1 | 416 | 46.9 |
| | Often Drunk | 85 | 26.4 | 237 | 73.6 |
| Respondent decides her health care | Respondent | 745 | 58.5 | 529 | 41.5 |
| | Respondent and Partner | 830 | 68.8 | 377 | 31.2 |
| | Partner only | 487 | 64.6 | 267 | 35.4 |
| | Someone else | 11 | 61.1 | 7 | 38.9 |
| | Other | 5 | 83.3 | 1 | 16.7 |
| | Null | 1062 | 64.0 | 598 | 36.0 |
| Respondent decides large household purchase | Respondent | 594 | 60.4 | 389 | 39.6 |
| | Respondent and Partner | 826 | 68.0 | 388 | 32.0 |
| | Partner only | 640 | 62.4 | 386 | 37.6 |

| **Features** | **Categories** | **Intimate Partner Violence** | | | |
|---|---|---|---|---|---|
| | Someone else | 17 | 60.7 | 11 | 39.3 |
| | Other | 1 | 12.5 | 7 | 87.5 |
| | Null | 1062 | 64.0 | 598 | 36.0 |
| | Respondent | 515 | 55.4 | 414 | 44.6 |
| Respondent decides on who to visit | Respondent and Partner | 1059 | 68.4 | 490 | 31.6 |
| | Partner only | 491 | 64.4 | 271 | 35.6 |
| | Someone else | 6 | 50.0 | 6 | 50.0 |
| | Other | 7 | 100.0 | 0 | 0.0 |
| | Null | 1062 | 64.0 | 598 | 36.0 |
| Respondent owns a house | Does not own | 2595 | 65.0 | 1398 | 35.0 |
| | Owns alone | 92 | 51.7 | 86 | 48.3 |
| | Jointly with Partner | 344 | 61.5 | 215 | 38.5 |
| | Jointly with Someone else | 76 | 54.7 | 63 | 45.3 |
| | Jointly with Partner and Someone else | 29 | 74.4 | 10 | 25.6 |
| | Both alone and jointly | 4 | 36.4 | 7 | 63.6 |
| Respondent Earns more than Partner | Earns more than | 119 | 54.8 | 98 | 45.2 |
| | Earns less than | 1164 | 62.5 | 698 | 37.5 |
| | Earns about the same | 131 | 65.2 | 70 | 34.8 |
| | Partner don’t contribute | 17 | 77.3 | 5 | 22.7 |
| | Don’t know | 27 | 52.9 | 24 | 47.1 |
| | Null | 1682 | 65.5 | 884 | 34.5 |
| Sex of household head | Male | 1789 | 64.5 | 986 | 35.5 |
| | Female | 1351 | 63.0 | 793 | 37.0 |
| Respondent Age Group | 15 -19 | 260 | 74.1 | 91 | 25.9 |
| | 20 - 24 | 578 | 66.3 | 294 | 33.7 |
| | 25 - 29 | 592 | 67.0 | 292 | 33.0 |

| **Features** | **Categories** | **Intimate Partner Violence** | | | |
| --- | --- | --- | --- | --- | --- |
| | 30 - 34 | 530 | 63.6 | 303 | 36.4 |
| | 35 - 39 | 536 | 66.8 | 266 | 33.2 |
| | 40 - 44 | 369 | 54.6 | 307 | 45.4 |
| | 45 - 49 | 275 | 54.9 | 226 | 45.1 |
| History of spousal abuse of the respondent's mother | No | 2787 | 66.5 | 1404 | 33.5 |
| | Yes | 290 | 47.7 | 318 | 52.3 |
| | Don’t know | 63 | 52.5 | 57 | 47.5 |

The distribution of intimate partner violence across the demographic and socio-economic spectrum of representative Ghanaian society shows that one in every three ever-married women has experienced intimate partner violence. While rural areas report a greater number of occurrences of intimate partner violence, both residential distributions have significant proportions of females who have ever experienced intimate partner violence. This implies that IPV is pervasive in all areas.

Women with a primary level of education had the highest level of intimate partner violence experience, followed by those who had no education at all, while those with the highest level of education were the least affected. This further emphasizes the need for educating girls’ children. Empowering women by educating them can help reduce the trauma of being subjected to intimate partner violence among Ghanaian women. This implies that women’s literacy at higher education levels can help curb the occurrence of intimate partner violence.

The study found a significant association between religious affiliation and the experience of IPV in Ghana. Women reporting no religious affiliation or adherence to traditional religion exhibited a higher prevalence of IPV than their Christian and Muslim counterparts. This correlation suggests that Christian and Islamic communities may be associated with protective factors against IPV, though the nature of this relationship requires further investigation to establish causality.

Women from the Guan, Ewe, and Guma ethnic groups, as well as those who identify with unnamed ethnic groups, experienced a greater occurrence of intimate partner violence. Approximately one-third of the population from the remaining ethnic groups reported ever being subjected to intimate partner violence. The experience of violence among intimate partners is the lowest among women from the Mande ethnic group. Moreover, women from the Central, Volta, Ahafo and Western regions in Ghana have a greater occurrence of intimate partner violence. In contrast, approximately one-third of the population of women from other regions are subjected to violence from their intimate partners. The highest level of intimate partner violence occurs in the Central Region, whereas the lowest level occurs in the Western North Region of Ghana.

Women belonging to the middle, lower and lowest wealth indices suffer more from their intimate partner than women belonging to the higher and highest wealth indices in Ghana. This aligns with the observation from the education level of the women. Women with higher education are more likely to be better remunerated, with them having the opportunity to belong to a higher wealth index.

Empowering women so that they can improve their wealth index status can assist in curbing the occurrence of violence among intimate partners.

Women whose partner has no education or has the lowest level of education suffer more violence from their partner. In contrast, those whose partner has a higher level of education are better off. Intimate partner violence experience is less common among women with well-educated partners. This also emphasizes the impact of education in improving the relationship between intimate partners.

Women are at the highest risk of experiencing IPV when their partners frequently consume alcohol, particularly when intoxicated. In contrast, women whose partners abstain from drinking report the lowest levels of IPV. When alcohol is involved, the likelihood and severity of violence increase significantly. Consistently, a partner’s alcohol consumption has been identified as a major contributing factor to the occurrence of IPV. This finding is also consistent with reports conducted in Pakistan and Liberia with reference to domestic violence [49,51]

Women who independently make decisions regarding their health, large household purchases, or visits to others face a higher risk of experiencing IPV. There is a significant association between IPV and indicators of women's autonomy in decision-making. Approximately two-thirds of women who make major decisions without their partner’s consent report experiencing IPV. Similarly, women who own a home, either independently or jointly with their partners, are more likely to suffer violence from their intimate partners.

Moreover, middle-aged women (between 40 and 49 years of age) suffer the most from their intimate partners. Interestingly, intimate partner violence seems to increase as the age group increases. It is lowest among women between 15 and 19 years, whereas it is highest among women between 40 and 49 years. Additionally, women with a history of spousal abuse suffer more violence from their intimate partner than those who never witnessed such violence from their parents.

## Demographic Analysis Based on Chi-Square ($\chi^2$) Test Result.

The association analysis of the dataset based on the chi-square ($\chi^2$) test is presented in this section. This provides insights into the potential associations between the dependent and independent variables. The purpose of the test is to establish whether certain socio-economic, demographic, and relational factors are significantly associated with the occurrence of intimate partner violence.

The chi-square test was conducted based on a normal 5% significance level of 5% by computing the $\chi^2$ statistics and the corresponding p-value for each independent variable. This assists in assessing the likelihood of the occurrence of IPV in relation to the categorical variables under observation based on the null hypothesis of independence between them and the target variable. The variables with p-values higher than the significance level were judged to have no significant association with the target variable; otherwise, those with lower p-values were judged to be statistically significant.

The chi-square test results indicate that most independent variables are significantly associated with the dependent variable. Table 4 presents the results of the $\chi^2$ test, which reveals the relationships between the dependent and independent variables. The recipient’s and the recipient’s partner’s educational levels, the region, the recipient’s wealth index, the partner’s drinking habits, autonomous decision-making and sole ownership of property all contribute to the occurrence of violence among intimate partners. Moreover, the age group and spousal abuse history are associated with the occurrence of IPV in Ghana. While place of residence and religion have little influence on the occurrence of intimate partner violence, the sex of the household head, ethnicity and earnings of the respondent have little or no significant associations with the occurrence of intimate partner violence.

Table 4: Results of the $\chi^2$ test showing the relationships between the dependent and independent variables

| Features | $\chi^2$ | P value |
| --- | --- | --- |
| Respondent Age Group | 67.52 | <0.001 |
| Residence | 10.5 | 0.001 |
| Educational Level | 79.72 | <0.001 |
| Religion | 27.73 | 0.001 |
| Ethnicity | 17.13 | 0.029 |
| Contraceptive Use | 74.28 | <.001 |
| Region | 70.43 | <.001 |
| Wealth Index | 40.78 | <.001 |
| Partner's Educational | 73.35 | <.001 |
| Respondent decides her health care | 29.48 | <.001 |
| Respondent decides on a large household purchase | 22.98 | <.001 |
| Respondent decides on whom to visit | 47.15 | <.001 |
| Respondent owns a house | 26.088 | <.001 |
| Respondent earns more than Partner | 10.03 | 0.04 |
| Sex of household head | 1.08 | 0.157 |
| Partner's drinking habit | 243.17 | <.001 |
| History of spousal abuse of respondent's mother | 88.72 | <0.001 |

## Models Performance Evaluations

The machine learning models were evaluated using four core classification metrics: accuracy, precision, recall, and F1-score. These metrics provide a comprehensive view of each model's ability to predict the presence or absence of IPV. The summarized results are presented in Table 5. The CatBoost model achieved the highest F1 Score (0.73) and a strong balance between precision and recall, making it the most well-rounded and effective model for IPV prediction. This can be attributed to its design characteristics for efficiently handling categorical variables without heavy preprocessing, enhancing its performance on the IPV dataset.

The LightGBM, XGBoost, and Random Forest have the highest accuracy scores,> 72 %, making them highly reliable and generalizable. These models are rooted in ensemble learning, thus emphasizing the superiority of combining multiple learners to reduce variance and bias. According to the Bias-Variance Tradeoff theory[52], ensemble models strike an optimal balance, reducing overfitting (variance) while capturing complex patterns (bias reduction). The performance of RF is in tandem with the report from literature [49,53,54].

KNN and ANN showed superior recall scores (0.80 and 0.75) respectively, meaning they were more effective at correctly identifying IPV cases. In health-related applications like IPV detection, recall is critical, as failing to identify actual cases can have serious consequences. The decision tree model performed moderately and can be considered a good baseline for comparison. Logistic regression performed the worst across all metrics, especially with a low recall of 0.47, making it unsuitable for this predictive task. This underperformance of the Logistic Regression, a linear regression model, indicates that it fails to capture the nonlinear relationship exhibited by the IPV dataset. This suggests that LR is unsuitable for complex classification, as is the case with the IPV.

The ensemble-based models (CatBoost, XGBoost, LightGBM, Random Forest) outperformed traditional models and neural networks in most metrics. The high performance of CatBoost, in particular, highlights the value of gradient boosting in tackling socio-behavioral classification problems like IPV prediction. Moreover, models with high recall (KNN, ANN) are essential when prioritizing sensitivity, ensuring that true IPV cases are not overlooked. These results are consistent with trends in contemporary research, with ensemble models (especially boosting-based) outperforming classical models in prediction, both in accuracy and balanced performance [49],[47]. The high recall of KNN and ANN also echoes literature priorities for sensitivity in health-related predictions [55]. The DT and LR underperformance are similarly reported in the literature [56,57]. Though interpretable, the simple decision trees do not exhibit the predictive power of ensemble or neural models in high-dimensional behavioural data.

Table 5: Performance evaluation results of the eight machine learning models.

| Models | Accuracy | Precision | Recall | F1 Score |
| --- | --- | --- | --- | --- |
| DT | 0.66 | 0.66 | 0.68 | 0.67 |
| KNN | 0.69 | 0.66 | 0.80 | 0.72 |
| LR | 0.59 | 0.62 | 0.47 | 0.53 |
| RF | 0.72 | 0.75 | 0.67 | 0.71 |
| XGBoost | 0.74 | 0.79 | 0.64 | 0.71 |
| LightGBM | 0.73 | 0.78 | 0.65 | 0.71 |
| ANN | 0.70 | 0.69 | 0.75 | 0.72 |
| Catboost | 0.74 | 0.77 | 0.68 | 0.73 |

Figure 3 shows the clustered bar chart for the models’ comparison, showing the metrics (accuracy, precision, recall and f1-score) side by side for each model. It visually represents the metric scores for each model to compare their performance.

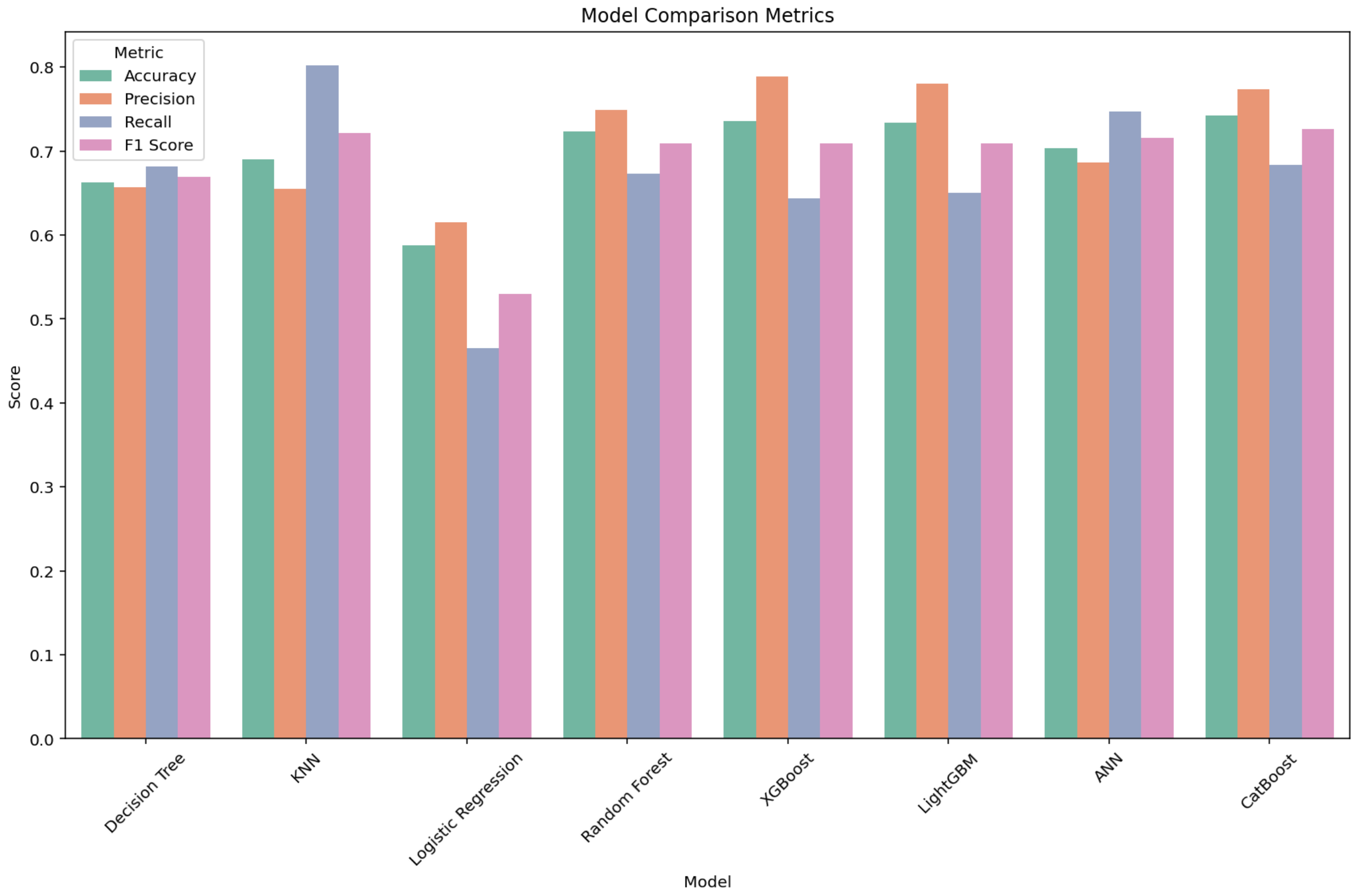

Figure 3: Clustered Bar Chart for Model Comparison

The confusion matrices presenting a percentage-based assessment of the classification performance across the eight models are shown in Figure 4. This presents each model’s strengths and weaknesses in predicting the cases of positive (class 1) and negative (class 0). The LightGBM and XGBoost models, with the true negative scores of 81.7% and 82.8% respectively, have the highest specificity scores among the models exhibiting better characteristics at confirming the absence of IPV with low false positives. These models are better suited for IPV confirmation and resource prioritization. On the other hand, KNN and ANN recorded the highest true positive scores of 80.2% and 74.7% indicating their lead in sensitivity score, making them ideal when false negatives are costly. Their performances make them a better option for IPV screening and early detection. The RF (TP = 67.3% and TN = 77.5%) and Catboost (TP = 68.3% and TN = 80.1%) demonstrate balanced performances regarding their true positive and true negative scores, indicating their reliability in predicting IPV. At the same time, the DT demonstrates balanced sensitivity and specificity. However, with a relatively high false positive rate, the LR recorded the least performance among the models, with high false negatives demonstrating poor sensitivity, making it too simple for high-dimensional or non-linearly separable datasets. The greedy node-by-node partitioning of the DT makes it susceptible to overfitting, thus limiting its generalizability [58], and the LR assumption of linear separability limits its performance on complex, nonlinear data.

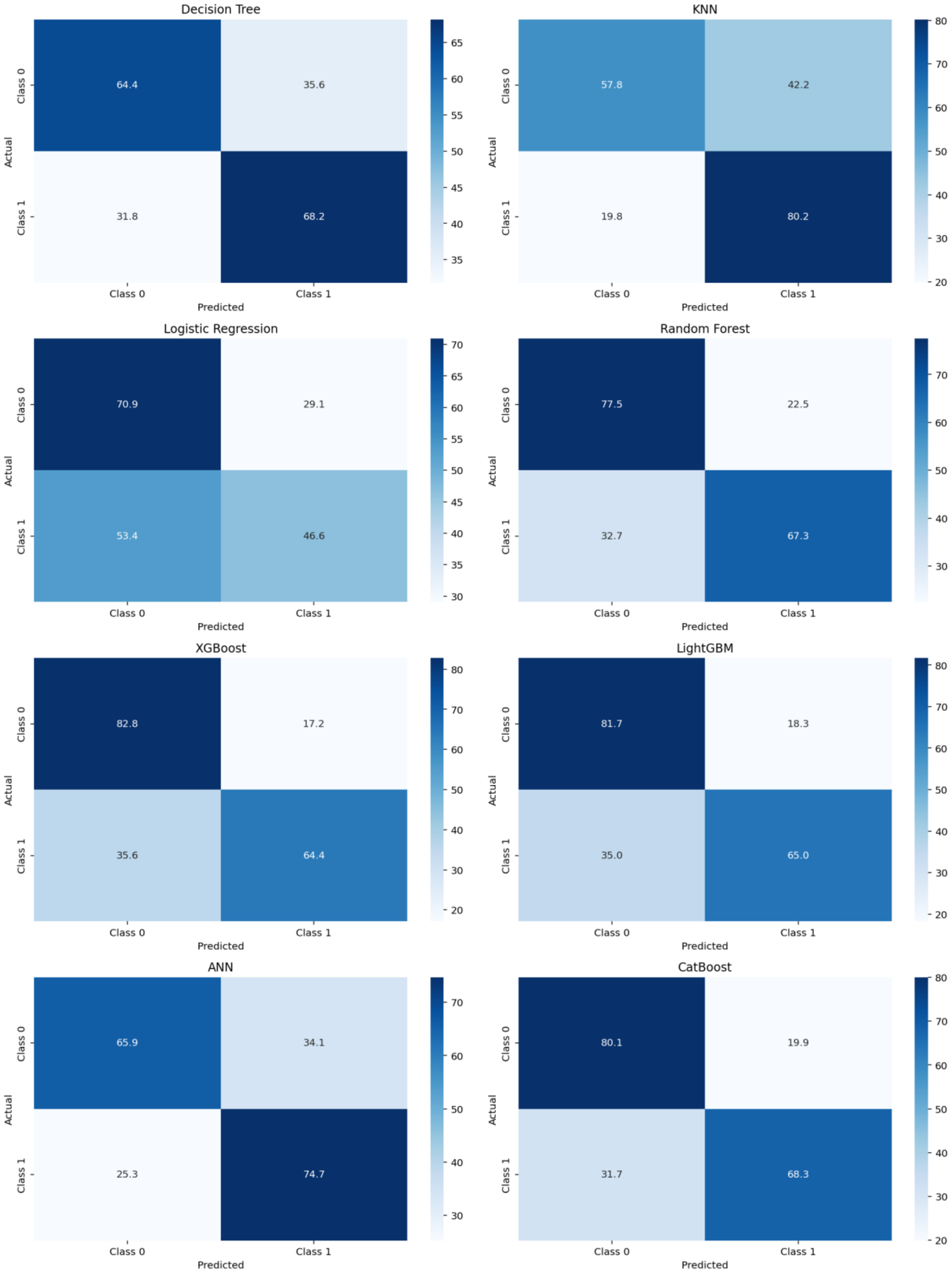

Figure 4: Confusion matrix for all the classifiers

The Receiver Operating Characteristics (ROC) curve evaluates the diagnostic ability of the different models, plotting the sensitivity (True Positive Rate) against the specificity (False Positive Rate (1-specificity)). The performance of binary classifiers in problem diagnosis is revealed through the ROC. Higher AUC indicates better model performance. This study helps reveal which of the algorithms performs best in finding intimate partner violence, which is in line with the primary goal of this study. The ROC curves for all the models are presented in Figure 5. The LightGBM, RF, XGBoost and CatBoost are the top-performing models with AUC > 80%. This indicates strong separability between the classes. This implies that these models are optimal for identifying IPV risk. The KNN and ANN demonstrate moderate performance of AUC scores of 76% and 74% respectively. Considering dimensionality reduction for KNN and hyperparameter tuning can enhance the performance of these two models. The DT and LR are the low performers of the models, yielding AUC scores of 64% each, AUC scores of 64% each, and AUC scores of 64% each, which is marginally better than random guessing (AUC = 0.5).

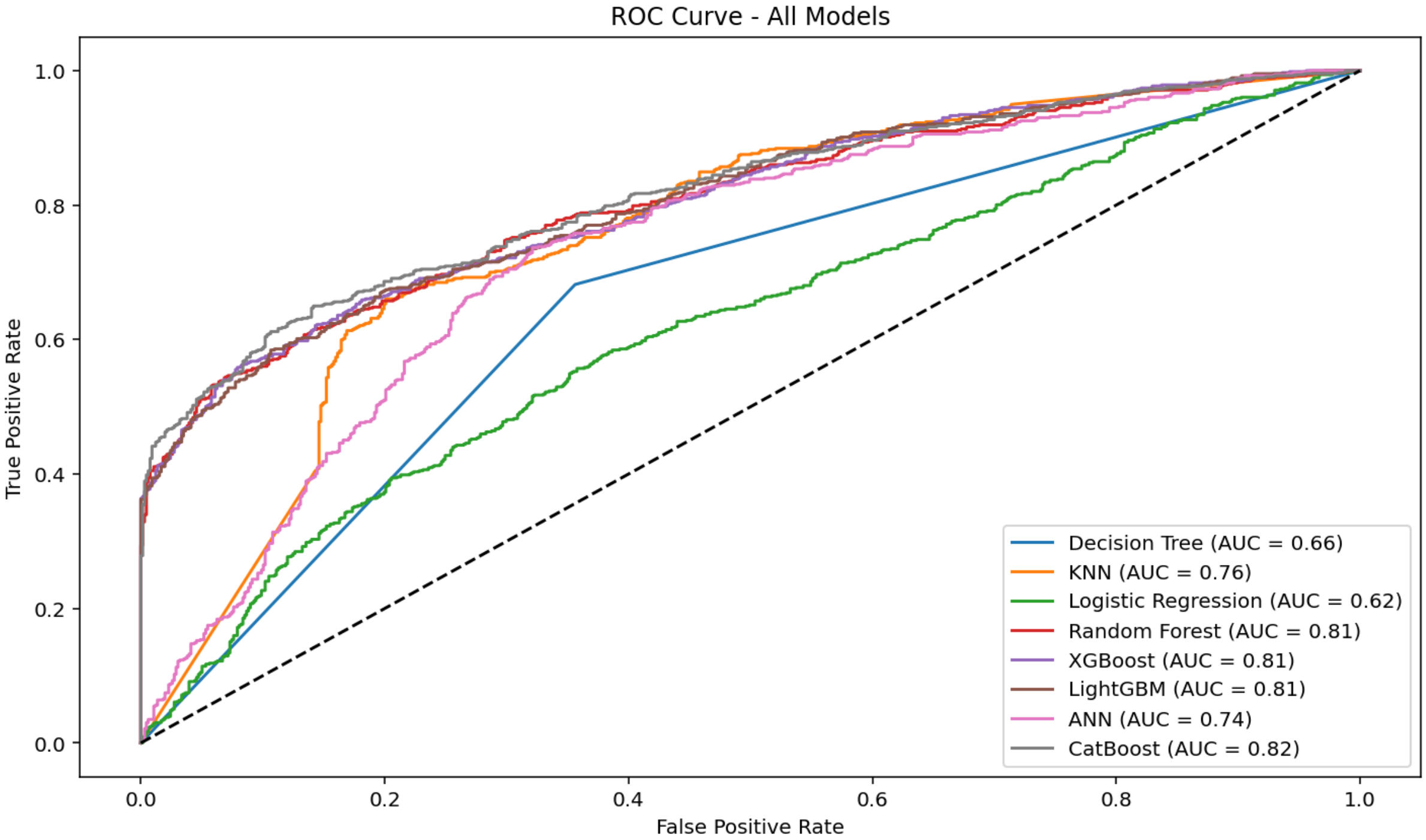

Figure 5: ROC curves for all the classifiers

## Model-based Feature Importance for the occurrence of IPV

The feature’s relevance describes the level of significance of the feature compared with others in relation to the dependent variable. In feature importance, scores are allocated to input features based on their utility to predict variables of interest. This approach provides a better understanding of the solution, and selecting key features can occasionally enhance the performance of a model. Five of the ML algorithms (RF, DT, LightGBM, XGBoost and CatBoost) were used to evaluate the importance of each feature with respect to the occurrence of IPV. Figures 6–10 show features for different models illustrated using horizontal bar graphs.

From this study, eight significant factors were identified by the model in relation to intimate partner violence: the educational level of recipients and that of their partners, lack of independence revealed by their inability to make important decisions, reliance on their partner for basic needs, and history of spousal abuse. This is consistent with reports from the literature. Reports from [54,59–61] identified the educational status of recipients and their partners as one of the predictors of violence against women. RF, LightGBM, and Catboost present the respondents' region as the most important feature in predicting IPV. DT identified respondent age as the most important feature, whereas XGBoost categorized a partner’s drinking habits as the most important feature.

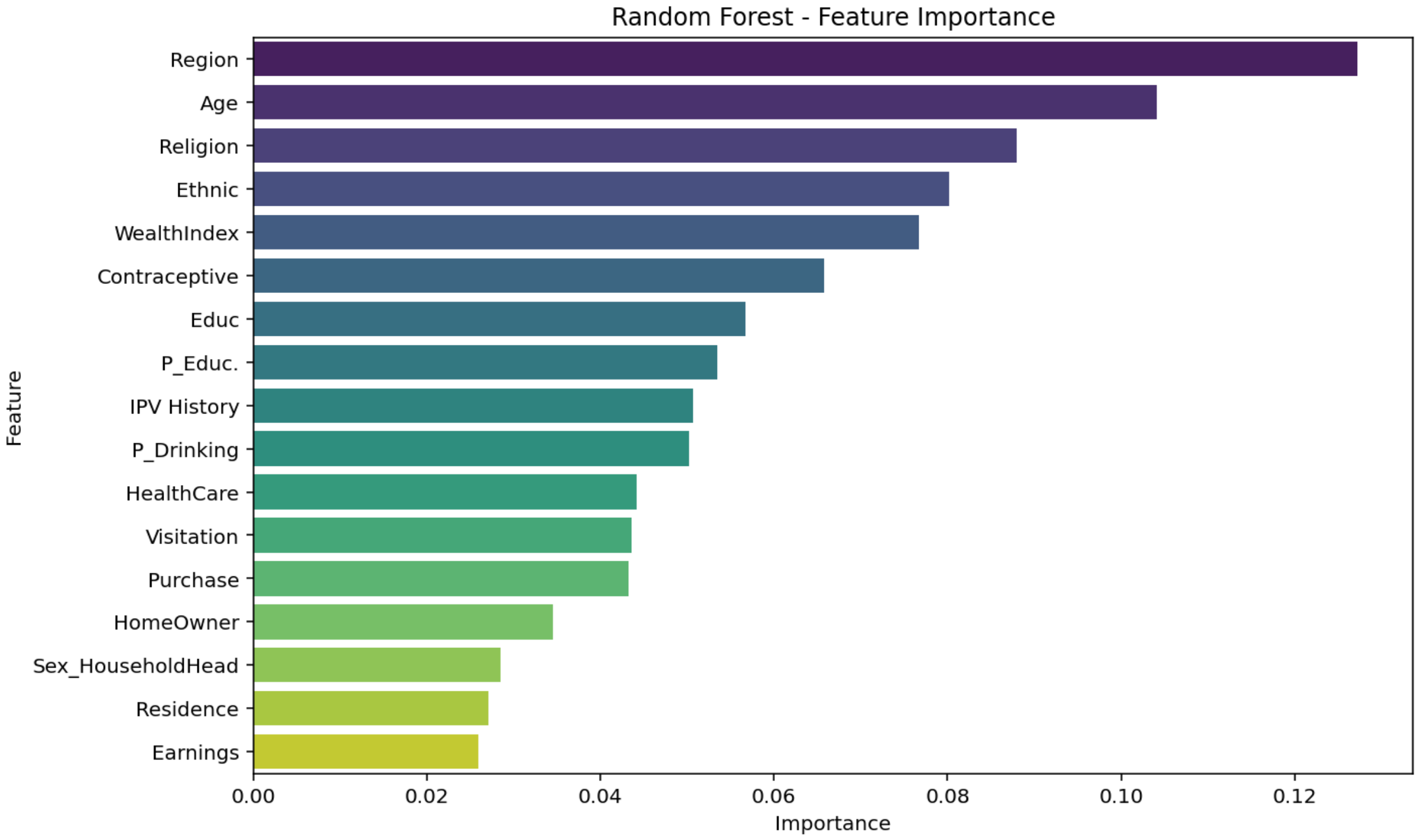

Figure 6: Feature importance in random forest

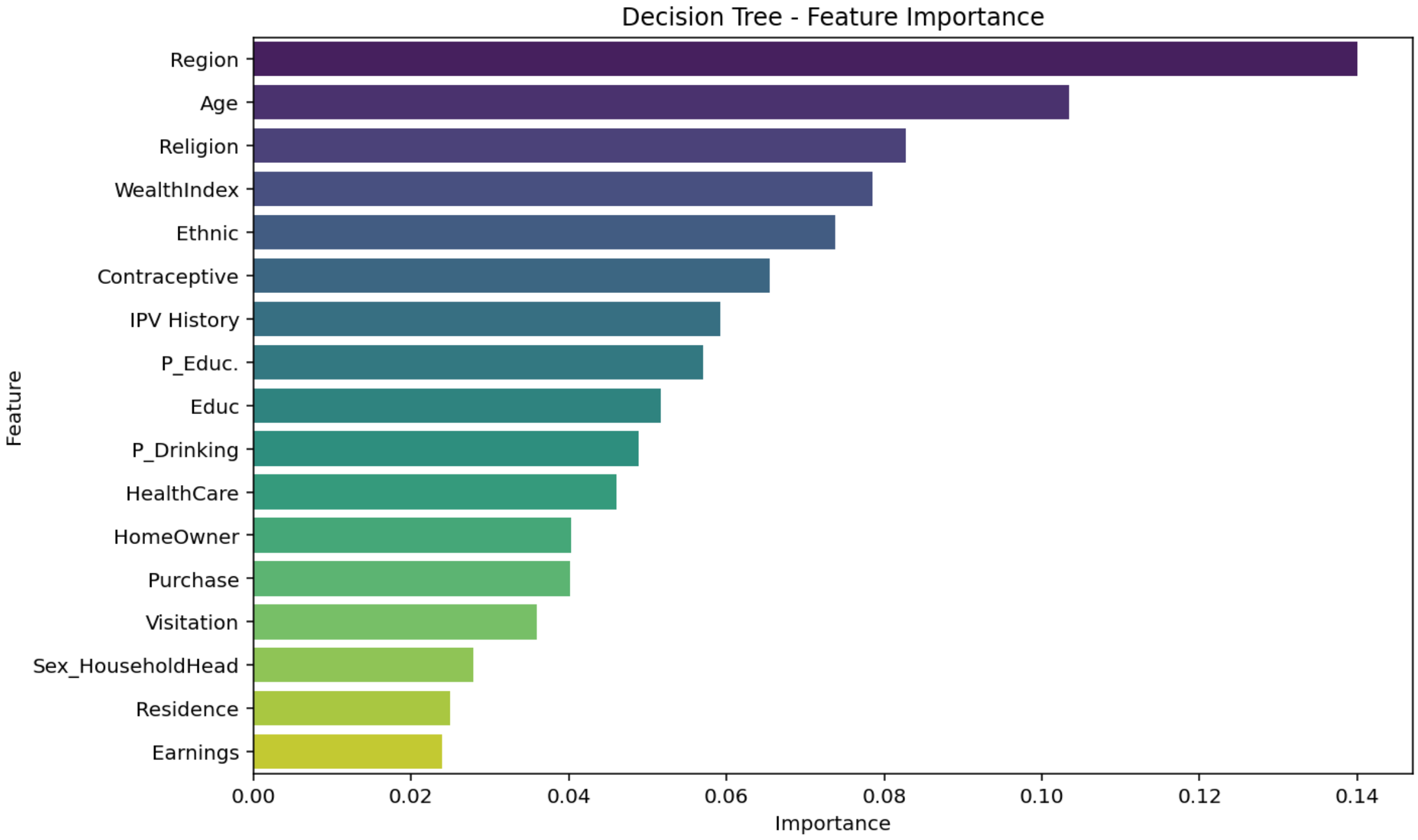

Figure 7: Feature importance in the decision tree

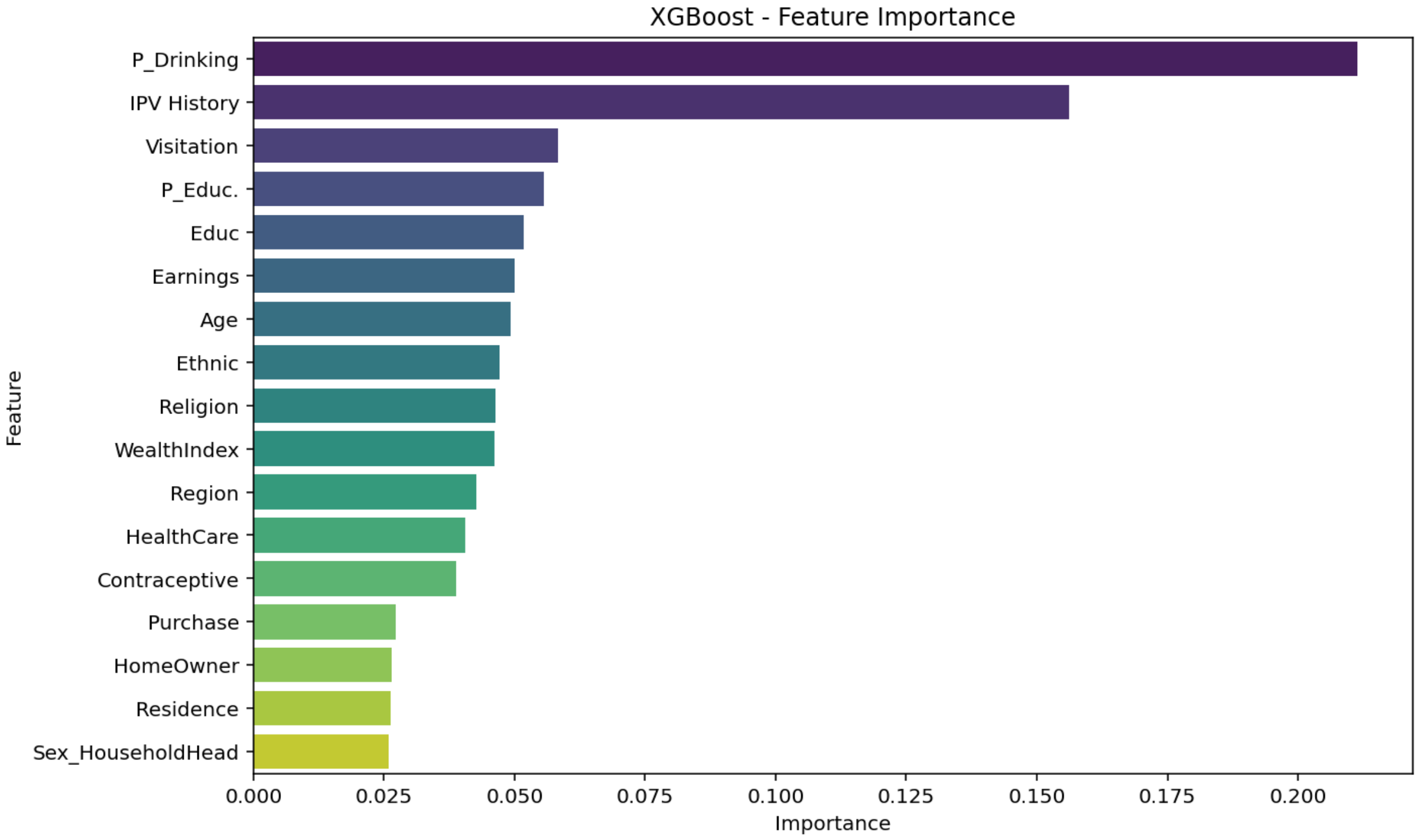

Figure 8: Feature importance in XGBoost

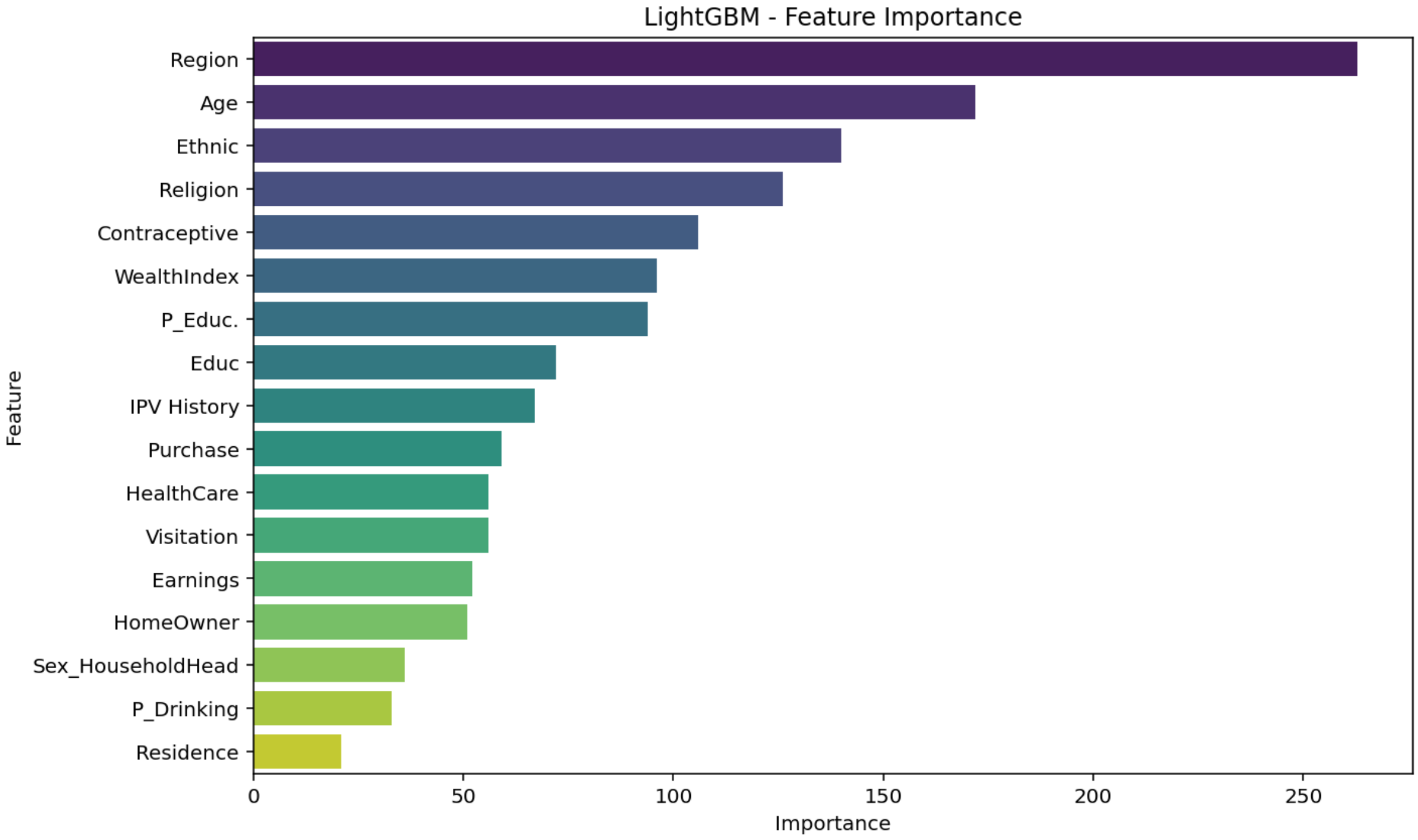

Figure 9: Feature importance in the LightGBM

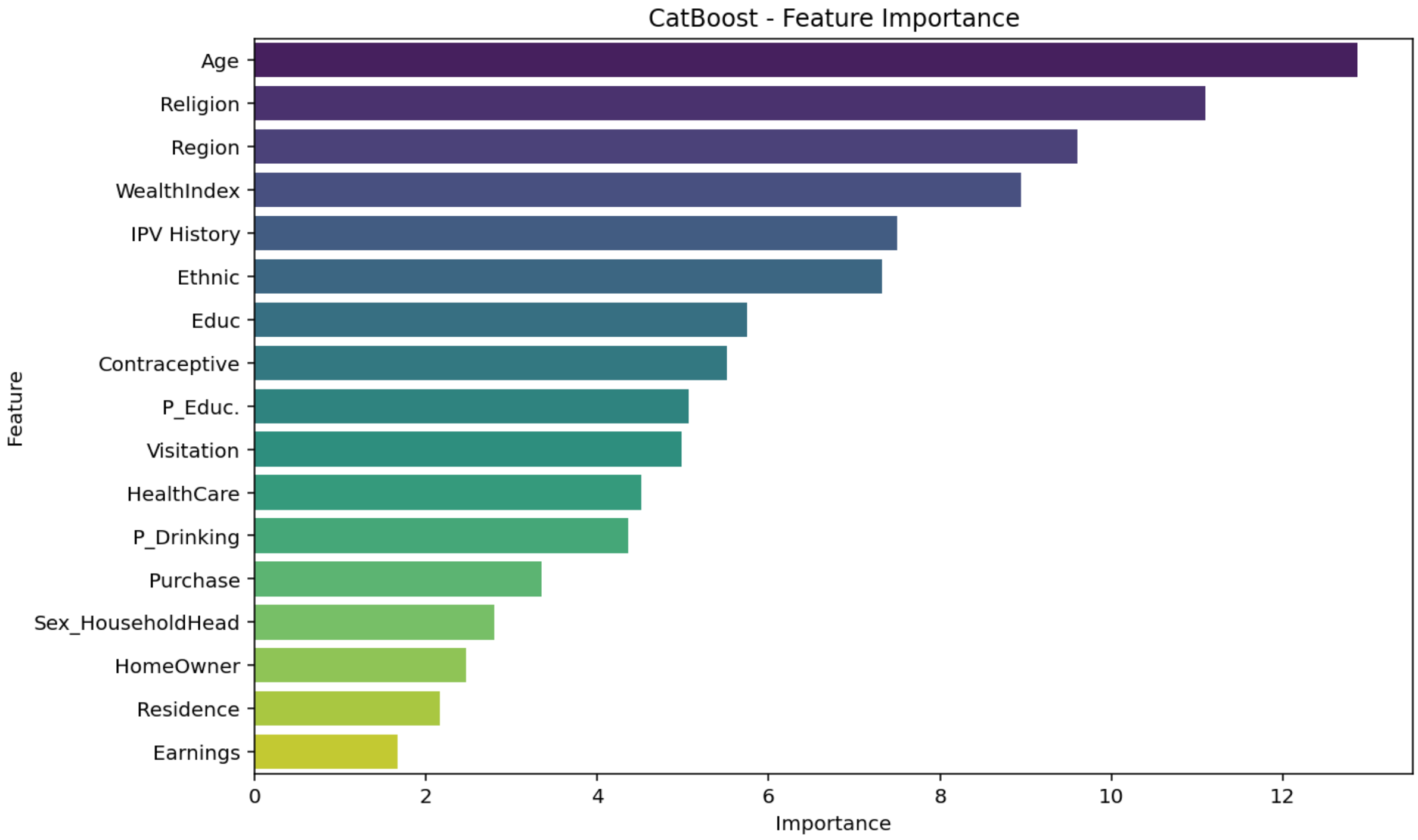

Figure 10: Feature importance in CatBoost

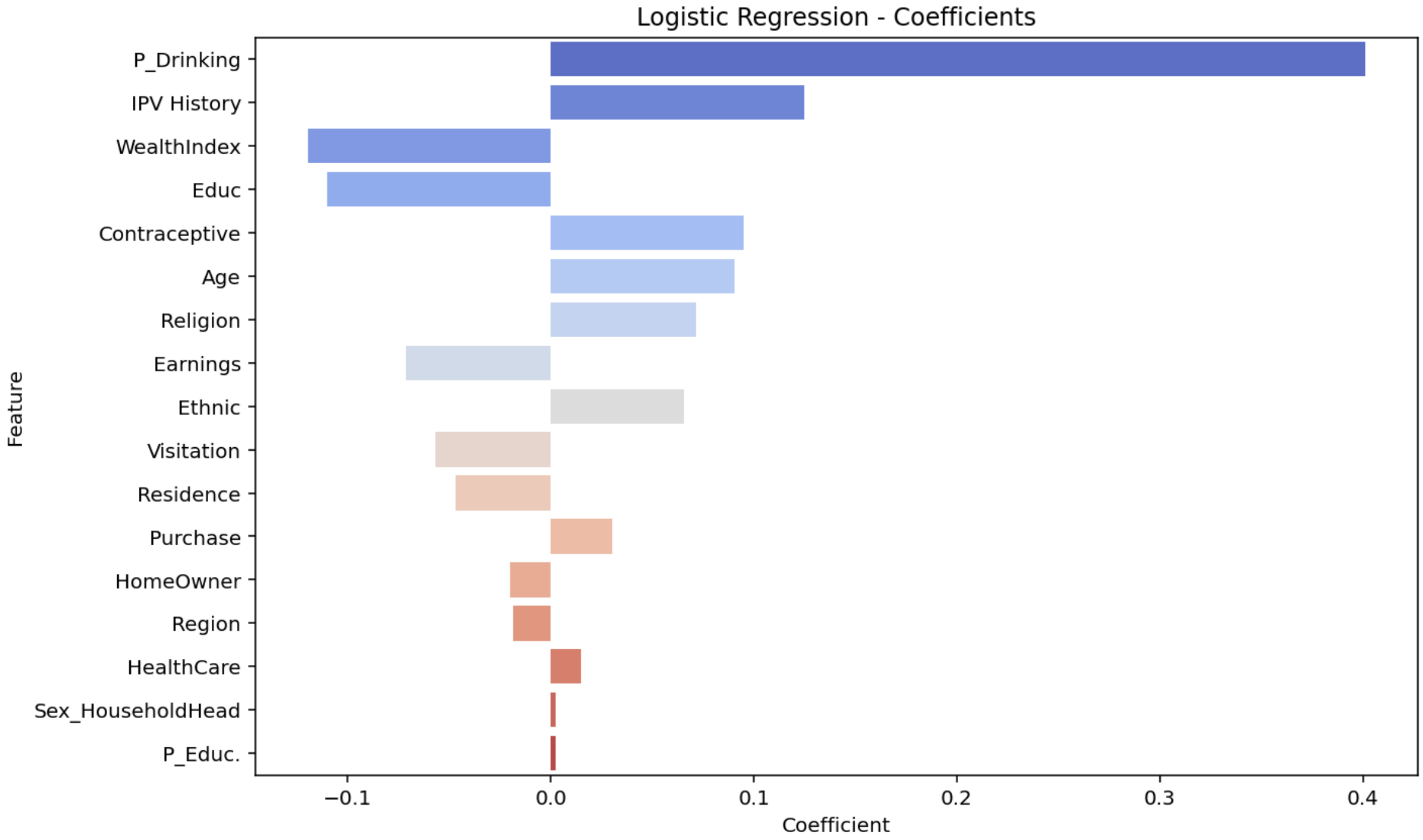

Figure 11: Logistic Regression – Coefficient

Figure 11 is a coefficient plot from a Logistic Regression model, which shows the influence of each feature on the model’s prediction. The values on the X-axis represent the coefficient values, while the features are presented on the Y-axis. Each bar represents the magnitude and direction (positive or negative) of the influence of each feature on the predicted outcome. Positive coefficients indicate that the feature increases the likelihood of IPV, while negative coefficients indicate that the feature decreases the likelihood of IPV. A partner’s drinking habit greatly increases the likelihood of IPV occurrence.

Other reports from the literature also confirm the contributory effect of the use of alcohol by an intimate partner on the occurrence of intimate partner violence. According to a report from Amusa et al. [11], this can be attributed to the instigating and inhibiting forces of the alcoholic drink.

## Explainability and Interpretability of Machine Learning Models

The Local Interpretable Model-agnostic Explanations (LIME) and Shapley Additive explanation (SHAP) techniques were employed to explain further and interpret an individual sample's prediction. The LIME [62] is a local model interpretability technique for investigating and analyzing relationships between input parameters and output, which the model represents [63]. The LIME technique tweaks the input parameters to observe its effects on the output. This tweaking assists in understanding the degree of accuracy of the model’s prediction while also investigating which input feature contributes to the prediction of the sample instance [64,65]. The LIME explanations for ANN, KNN and LR are presented in figures 12-19.

The SHAP[66] technique uses the game theory principle for local explanations of the model’s prediction, with the input features acting as the potential players that can either participate or not, while the model serves as the rules of the game. SHAP evaluates a model using several combinations of the input features and finds the average difference in the output when a feature participates and when it is absent to compute the Shapley values [67]. The Shapley values representing this difference indicate the feature’s contribution to the prediction made by the model [64]. The SHAP explanations for Catboost, LightGBM, XGBoost, DT and LR are presented in figures 20-22, respectively.

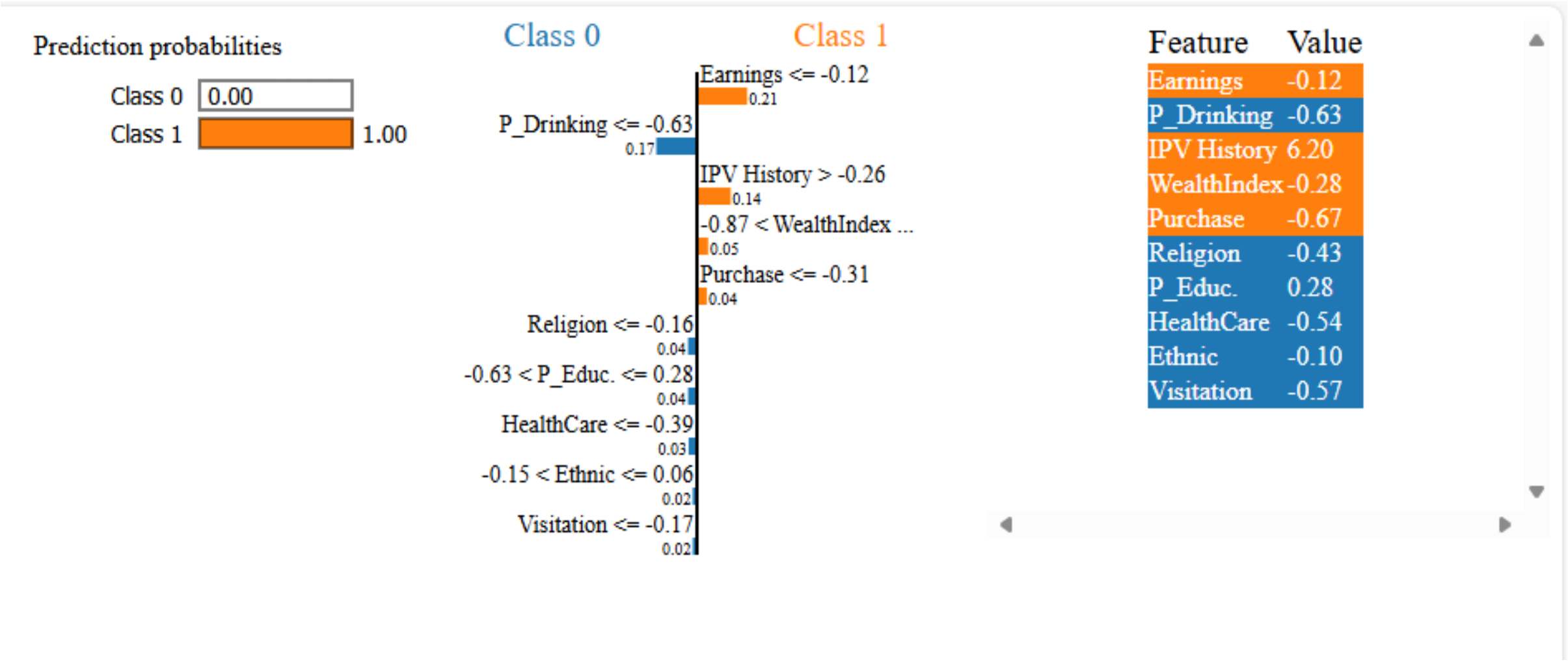

Figure 12: LIME explainability for ANN Model

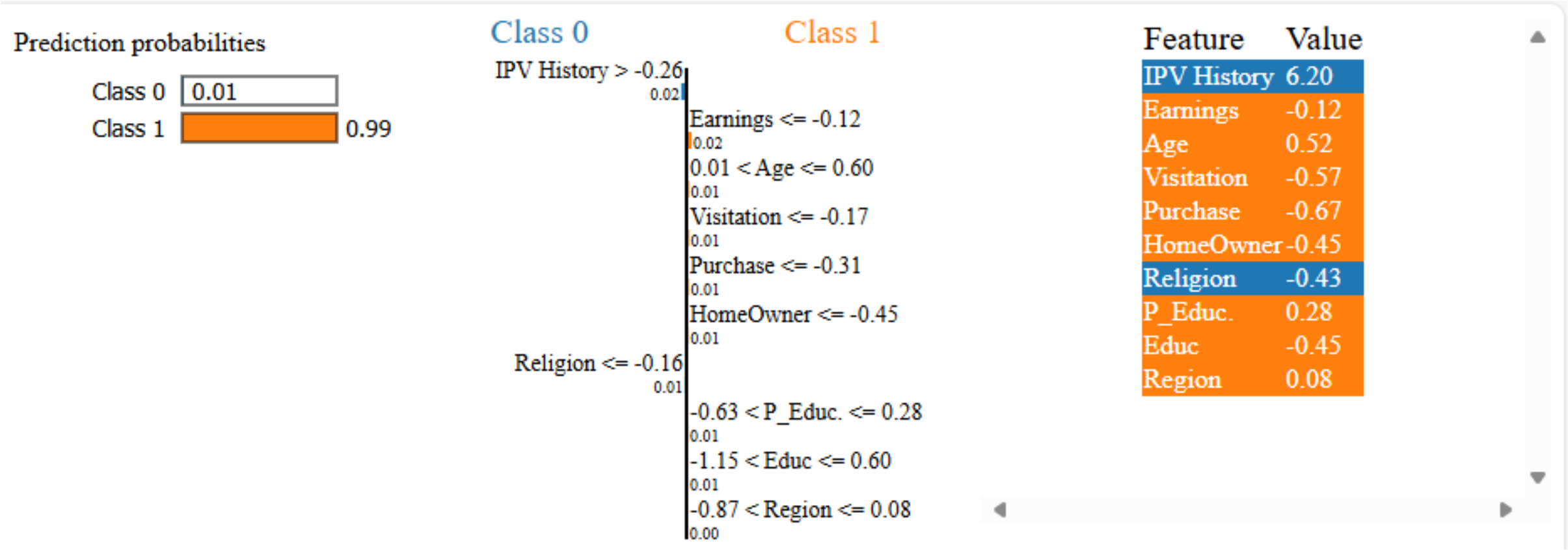

Figure 13: LIME explainability for the CatBoost Model

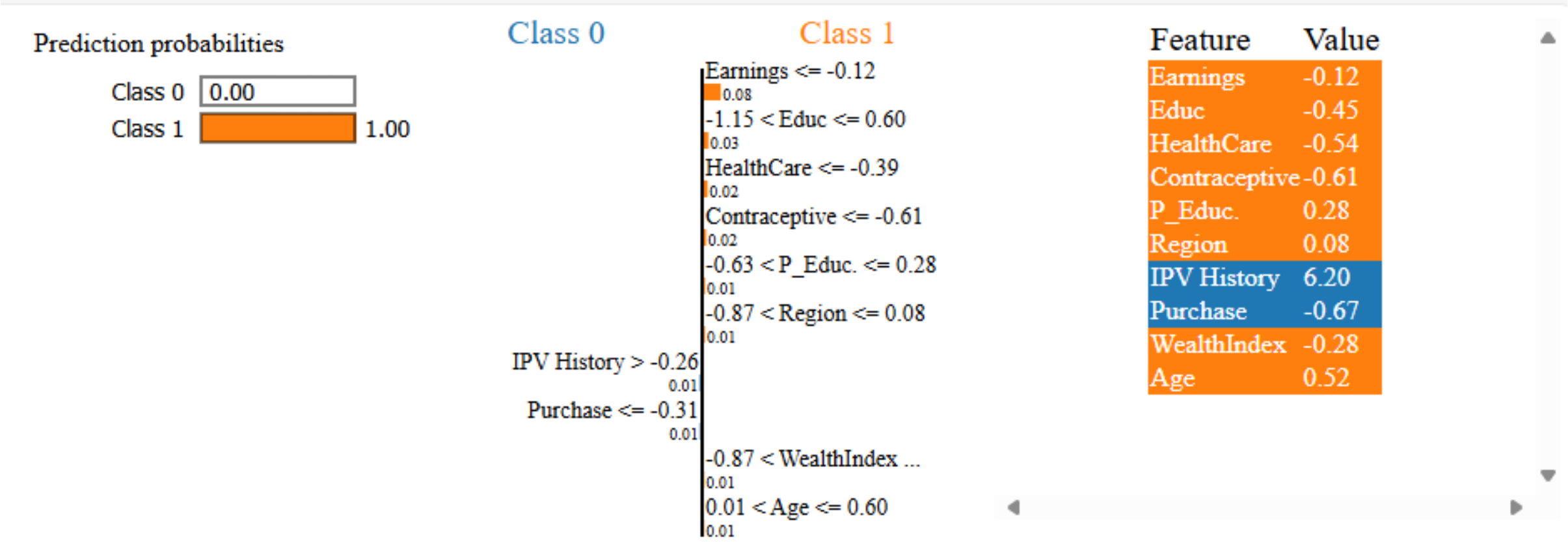

Figure 14: LIME explainability for the Decision Tree Model

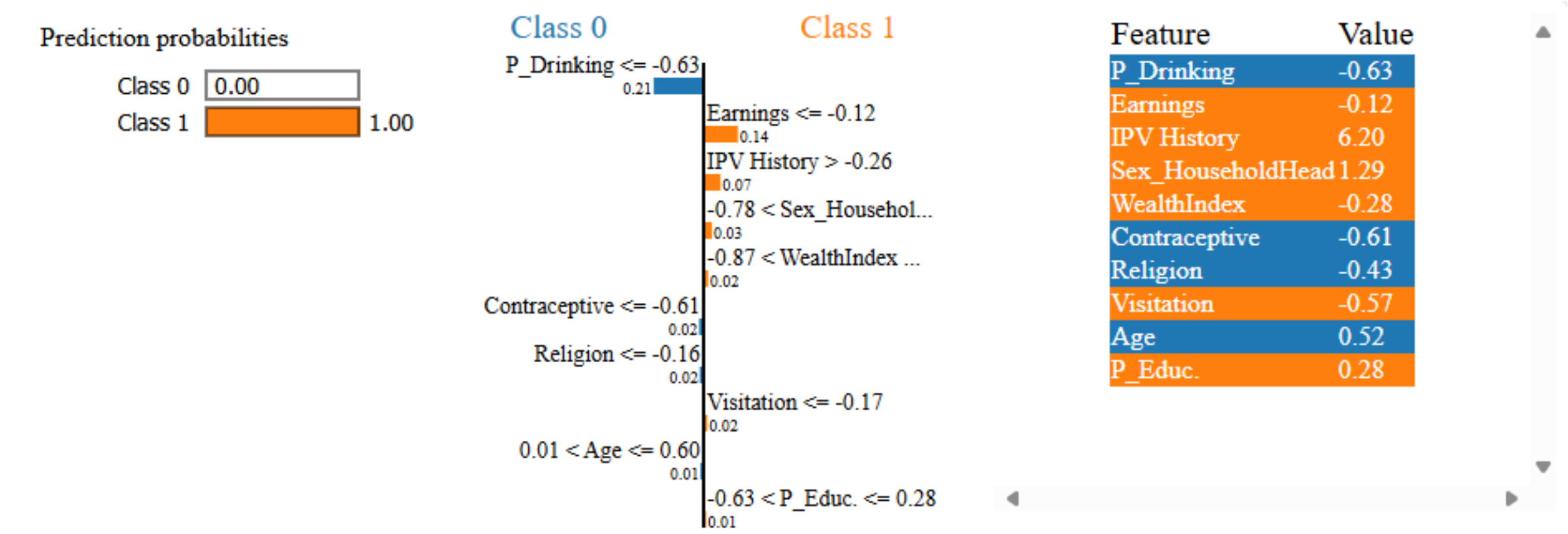

Figure 15: LIME explainability for KNN Model

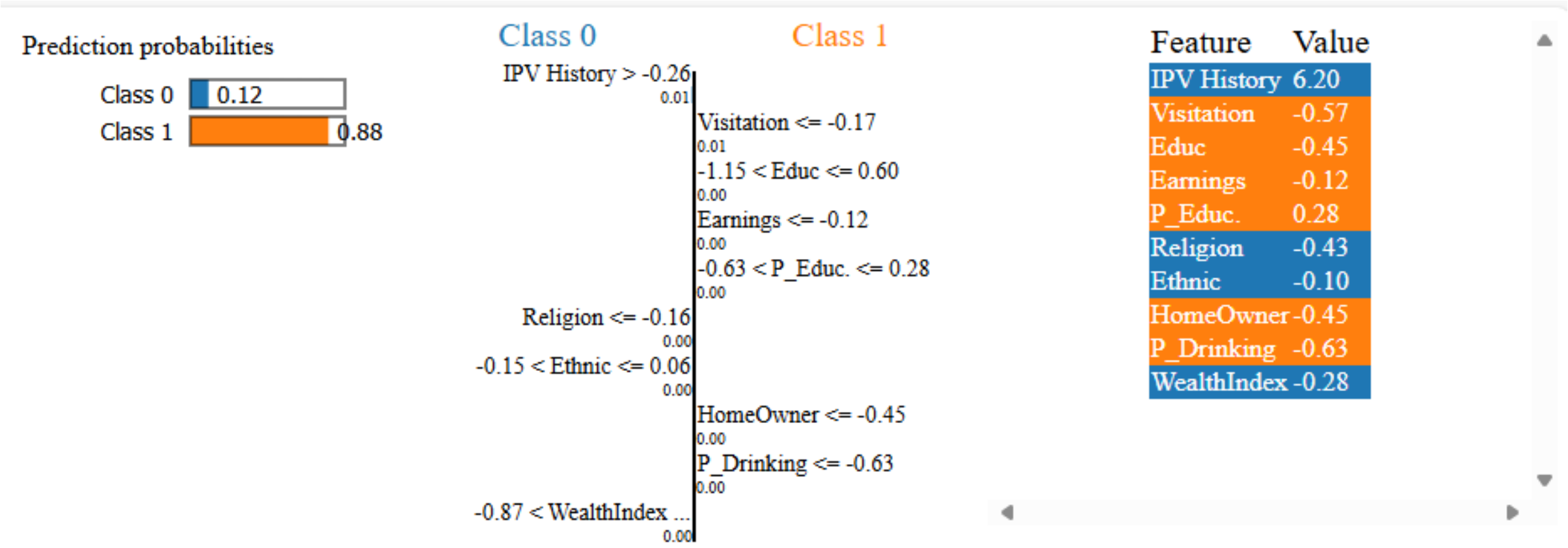

Figure 16: LIME explainability for LightGBM Model

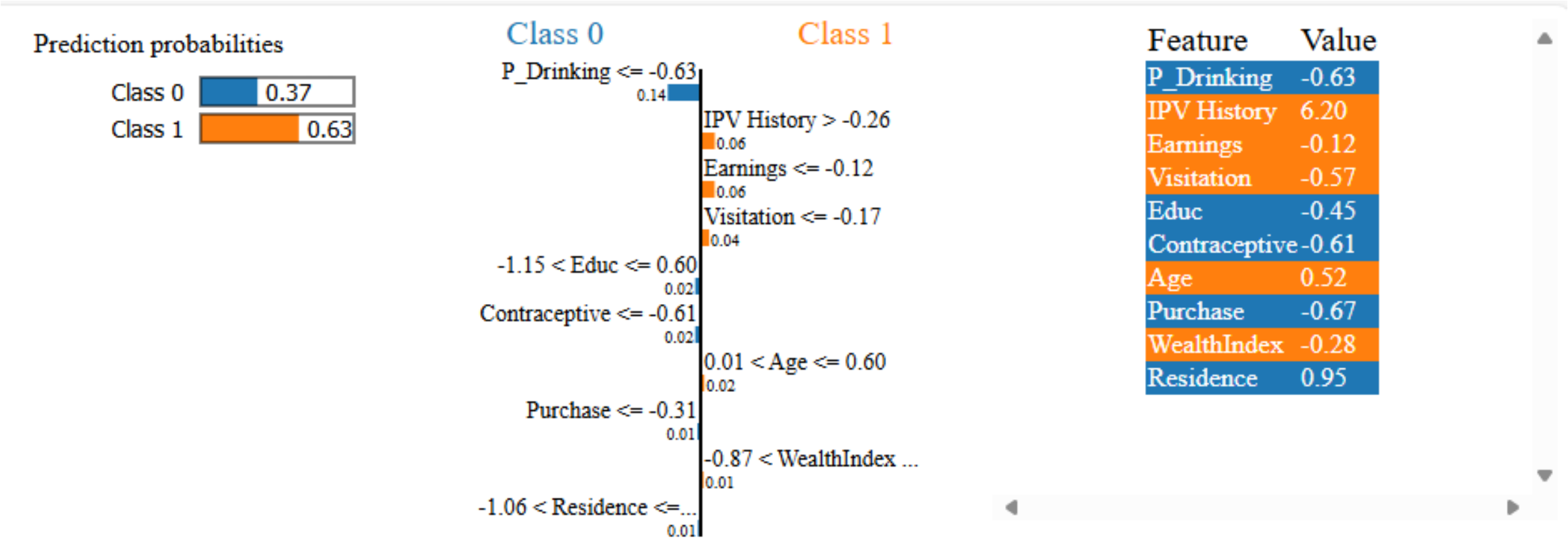

Figure 17: LIME explainability for the LR Model

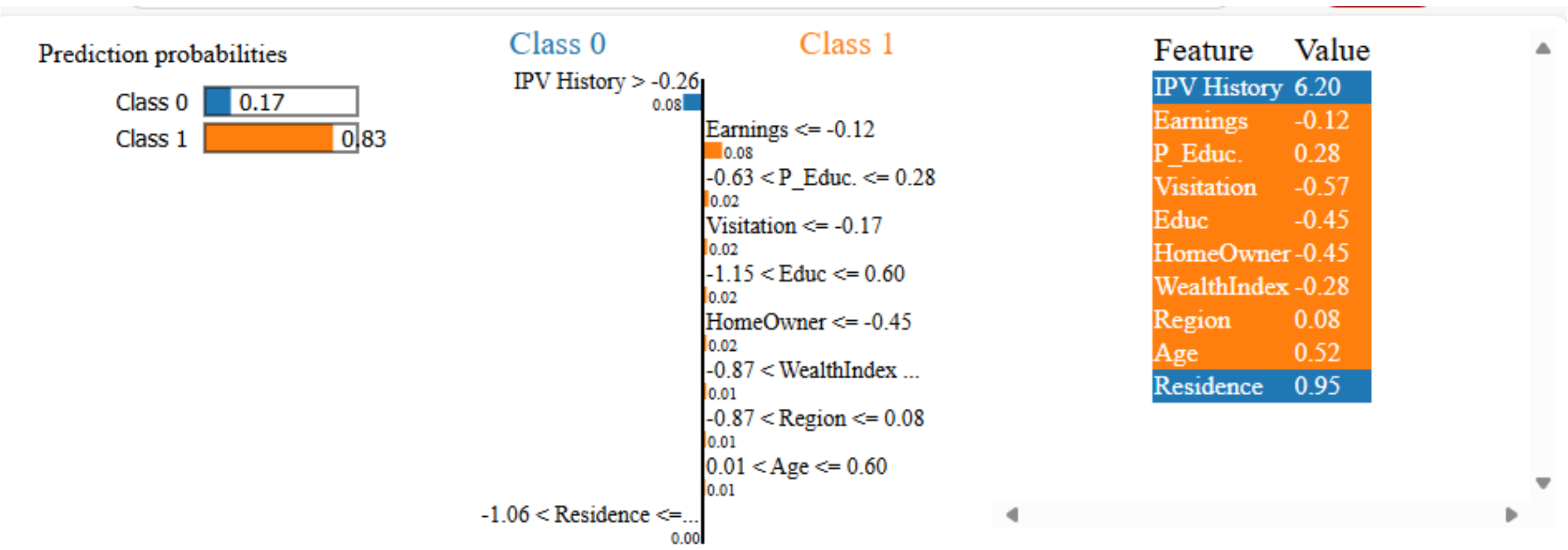

Figure 18: LIME explainability for RF Model

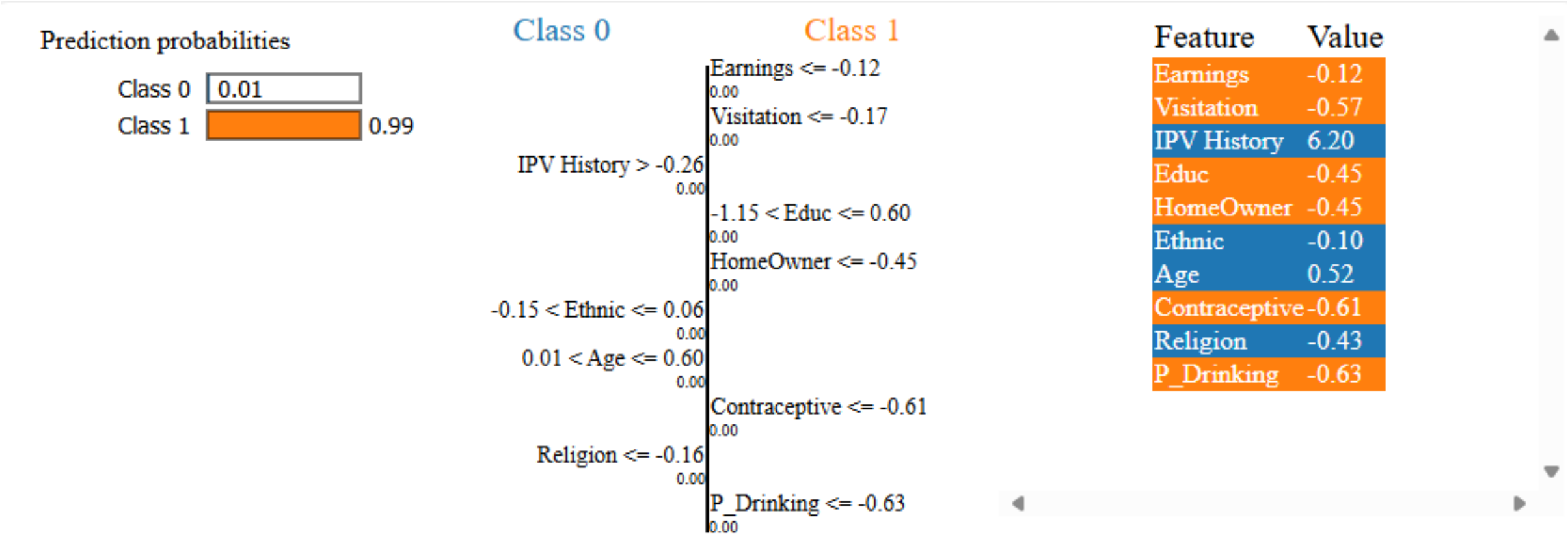

Figure 19. LIME explainability for XGBoost Model

The LIME explanation for the different models indicates the sample instance’s percentage probability of confidence in experiencing IPV or not. The rationale for this prediction is further explained by indicating how each input feature contributed to the predicted outcome. LIME explanations for individual predictions helped verify that specific socio-demographic attributes were critical in influencing predictions at the instance level, providing trust and transparency for the model outputs.

For the SHAP technique, the explanation for predicting an outcome is provided by computing each feature’s contribution to the prediction. The features are plotted on the Y-axis while the values on the X-axis indicate the impact of the feature (positive or negative) on the model’s prediction. Each dot represents a data point, colour-coded by the feature’s value (red = high, blue = low). Positive SHAP values push the prediction towards 1, indicating the presence of IPV, while negative values push it toward 0, indicating the absence of IPV.

SHAP helps quantify and visualize the impacts of the features transparently, building trust in the model's decisions. SHAP summary plots indicated that features like “Partners’ Drinking Habit”, “Region”, “Age” and “IPV History” were consistently among the most important predictors across tree-based models.

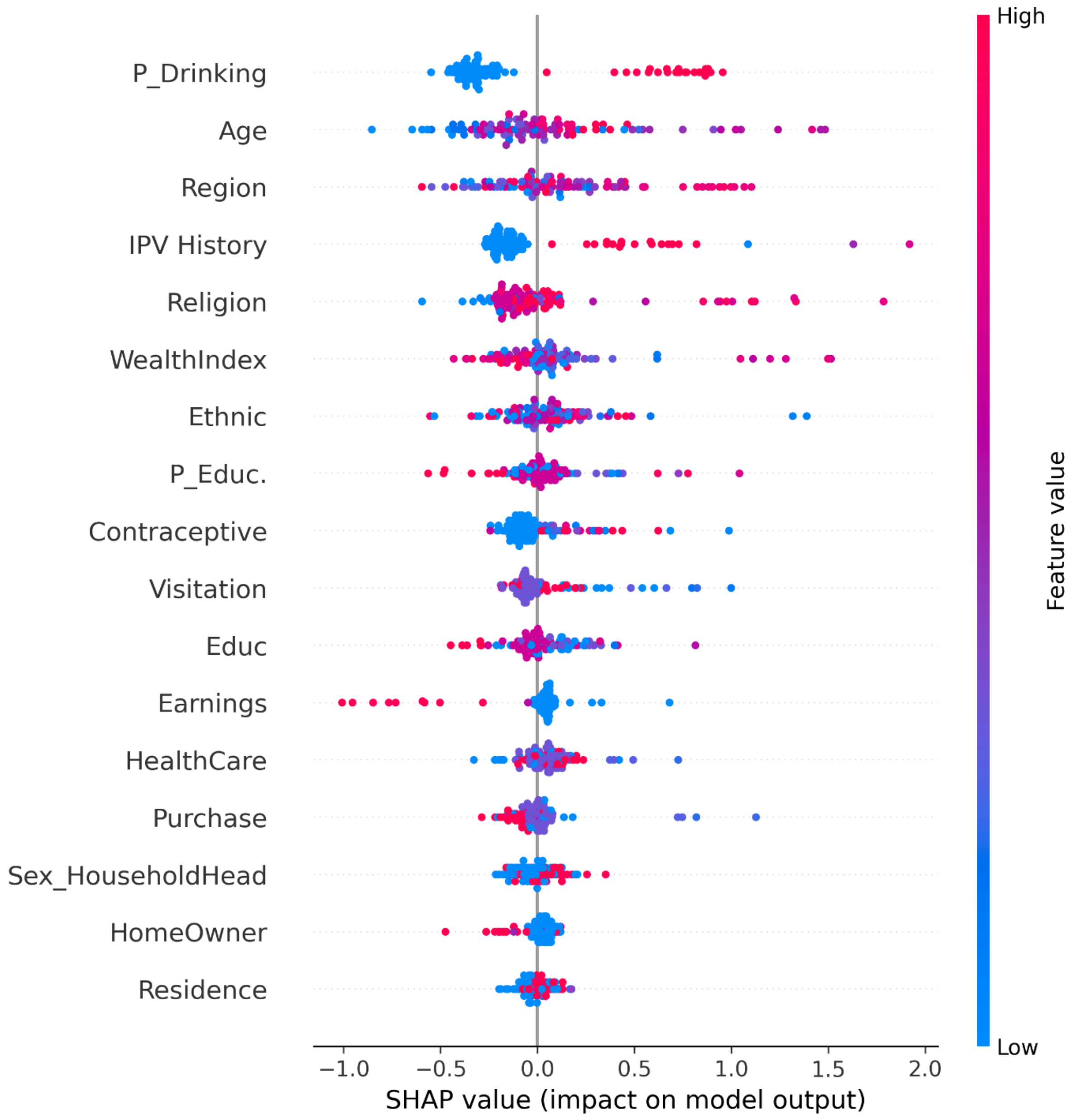

Figure 20: SHAP explainability for the CatBoost Model

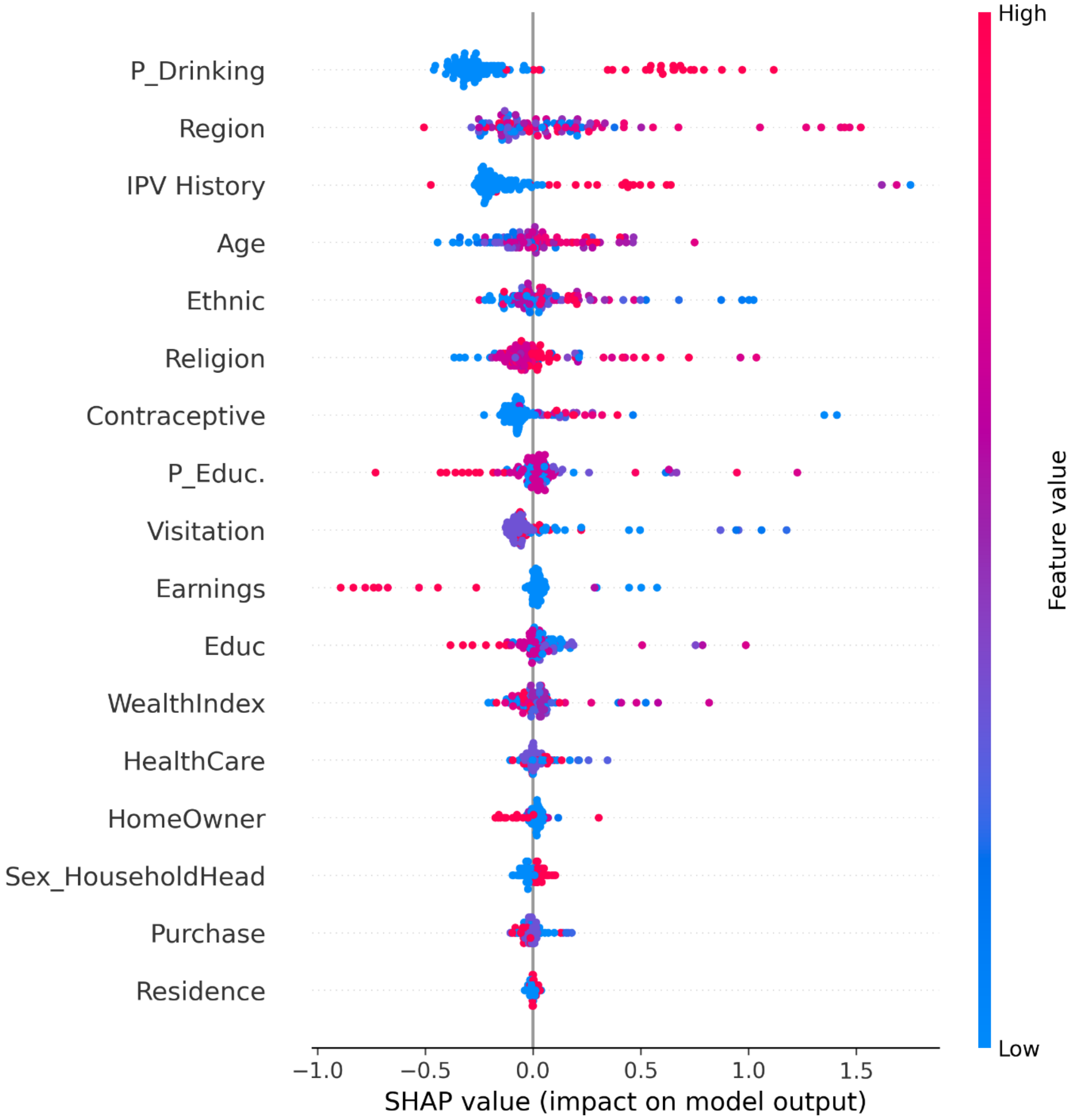

Figure 21: SHAP explainability for LightGBM Model

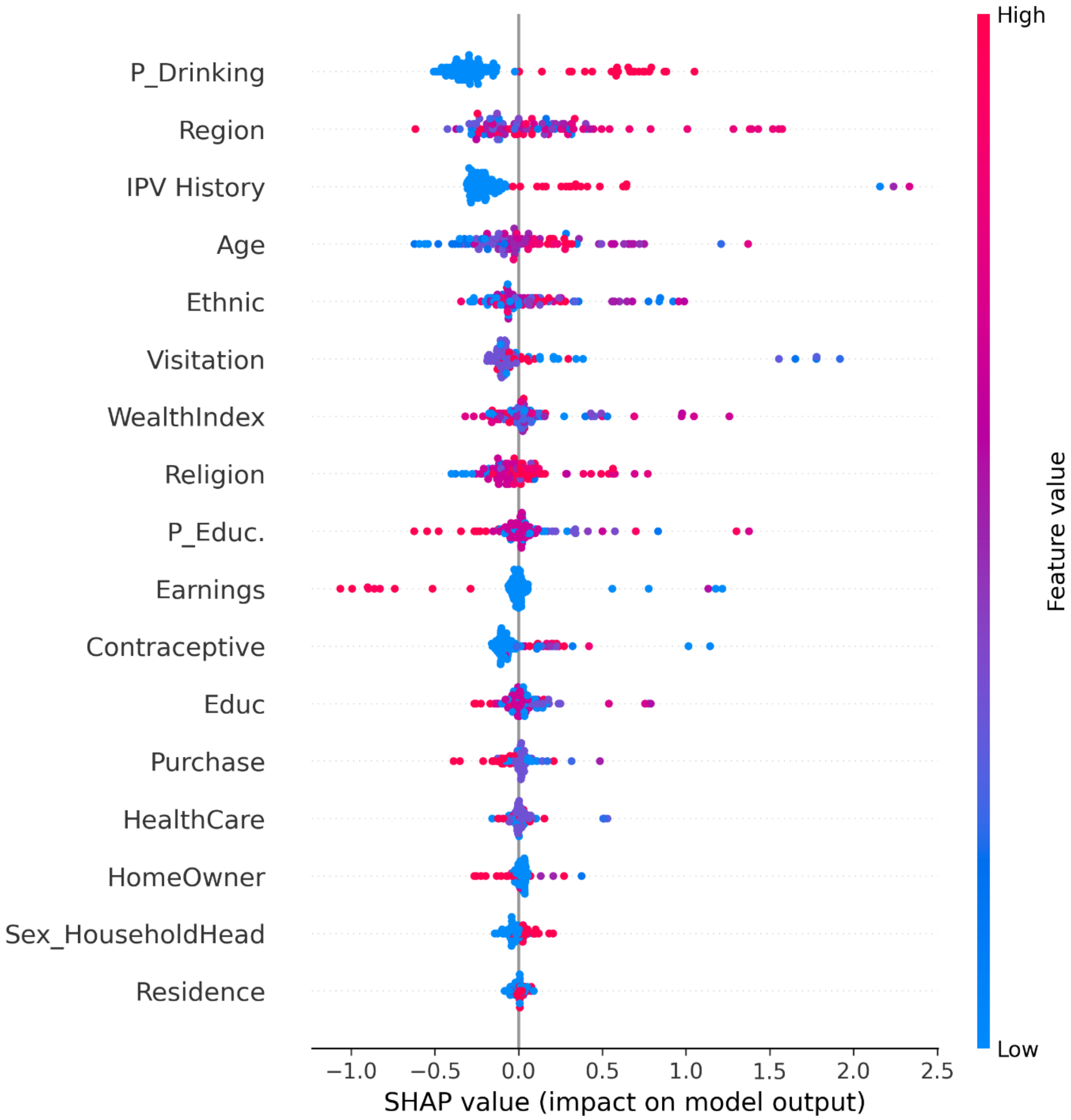

Figure 22: SHAP explainability for XGBoost Model

The comparative analysis revealed a clear hierarchy in model performance, with ensemble methods, specifically the CatBoost, LightGBM, XGBoost, and Random Forest, achieving superior predictive accuracy (up to 74%) and F1-scores (up to 0.73). This outcome highlights the effectiveness of these algorithms in managing the complexity and high-dimensionality characteristic of socio-behavioral datasets. Their ability to model non-linear relationships and interactions while mitigating overfitting through bias-variance trade-off optimization proved critical. In contrast, traditional statistical models, such as Logistic Regression, demonstrated markedly lower performance, highlighting their limitations in capturing the intricate predictor dynamics inherent in IPV data. Furthermore, the high recall rates observed in KNN and ANN models (80% and 75%, respectively) suggest their potential utility in screening contexts where the cost of false negatives, failing to identify actual IPV cases, is exceptionally high.

Moreover, model interpretability, facilitated by SHAP and LIME, consistently identified key predictors aligned with established socio-ecological frameworks. Partner's alcohol consumption emerged as the most salient feature, corroborating global evidence on its role in exacerbating aggression. Indicators of women's autonomy, such as decision-making independence, were associated with an elevated risk of IPV, suggesting that challenges to patriarchal norms may trigger retaliatory violence in specific contexts. Socioeconomic determinants were also strongly predictive, including lower educational attainment, economic disadvantage, and regional disparities (e.g., residence in Ghana's Central Region). Furthermore, a history of witnessing interparental violence during childhood was a significant risk factor, indicating a pattern of intergenerational transmission. These findings empirically validate the multifaceted nature of IPV and underline the necessity for interventions simultaneously targeting individual, relational, and community-level factors.

It is worth noting that the practical implications of the machine learning framework presented in this paper are multifold. First, it enables early identification by providing risk scores that can guide proactive health and social services engagement. Second, the model outputs can inform strategic resource allocation, prioritizing sub-populations and regions with elevated prevalence for targeted programs. Third, the insights into key predictors, such as alcohol use and education, offer an evidence base for designing prevention campaigns. However, the deployment of such predictive tools necessitates careful consideration of limitations. The reliance on cross-sectional data precludes causal inference, warranting future validation with longitudinal datasets. Further external validation across diverse cultural contexts is essential to ensure generalizability. Crucially, ethical deployment requires robust safeguards to prevent stigmatization and misuse, and future research must focus on integrating predictive analytics with evidence-based interventions to evaluate their real-world effectiveness.

In summary, the current study has proven that machine learning and explainable AI can provide a powerful toolkit for understanding and combating intimate partner violence. Thus, by moving beyond traditional statistical methods, the study has shown that ML models can uncover complex patterns, prioritize risk factors, and support evidence-based decision-making. Therefore, the study advances methodological rigor in IPV research and offers a replicable framework for addressing other forms of gender-based violence and global public health challenges. ML-based systems can be relevant in creating safer, more equitable societies with continued refinement and ethical deployment.

## Current Limitations and Open Challenges for Future Work

While this study presents a robust machine learning framework for predicting IPV using the 2022 Ghana DHS data, several research limitations remain, but at the same time, these present avenues and constructive research opportunities for future investigation.

- The models developed in this study were trained and validated on a single national dataset. Therefore, regarding generalizability and cross-national validation, a significant future direction will involve external validation on the study untilzed DHS datasets from other countries with varying socio-cultural contexts. We believe this would assess the transferability of the models and help distinguish universal predictors of IPV from those specific to Ghana.
- The cross-sectional nature of the DHS data limits analysis to a single point in time. So, it would be interesting to see how incorporating longitudinal data models the temporal evolution of IPV risk. This would be crucial for predicting recurrence and understanding the long-term impact of interventions, moving from static prediction to dynamic risk assessment.

- The current study is primarily analytical. Therefore, a critical next step would be integrating the best-performing models into a user-friendly, real-time decision-support tool for healthcare providers and social workers. Such a system would require careful consideration of usability, data privacy, and integration into existing workflows in resource-constrained settings.
- Our study compared standard machine learning algorithms, and therefore, future research could explore more sophisticated approaches, such as ensemble stacking to combine the strengths of multiple top-performing models, or graph neural networks to model complex relational structures within household data that are not captured by traditional features.
- More so, our study did not include a formal fairness audit of the models across sensitive subgroups (for example, by ethnicity, region, or wealth index). It would be interesting to incorporate fairness-aware machine learning techniques to identify and mitigate potential biases, which would ensure that predictive tools do not perpetuate or exacerbate existing inequalities.
- In terms of causal inference beyond correlation, the identified relationships are associative. Therefore, employing causal inference methods, such as propensity score matching or instrumental variable approaches, on quasi-experimental data could help move beyond prediction to identify potential causal drivers of IPV, which is vital for designing effective interventions.
- The current study's findings should be regarded as inconclusive due to the inherent limitations of the survey data employed. Incorporating Natural Language Processing methods could enrich contextual understanding and enhance predictive accuracy for high-risk cases by leveraging complex unstructured sources such as crisis hotline transcripts or clinical notes.

## Conclusion

This study applied a suite of machine learning algorithms to the most recent nationally representative survey data in Ghana to predict the occurrence of intimate partner violence (IPV). Extensive data preprocessing techniques, including handling missing values, scaling, normalization, and class balancing, were implemented to enhance data quality and support optimal model performance. The algorithms used in this study include DT, CatBoost, KNN, ANN, LightGBM, RF, LR, and XGBoost. In addition to predictive modeling, the study examined the significance of socio-demographic factors using the chi-square test. The findings identified key predictors of IPV, including the educational levels of the respondent and their partner, contraceptive use, geographic region, wealth index, alcohol consumption by the partner, decision-making autonomy, and sole ownership of property.

Performance evaluation using accuracy, precision, recall, and F1-score metrics showed that CatBoost, LightGBM, XGBoost, and Random Forest achieved the highest predictive accuracy and F1-scores. These models demonstrated strong sensitivity, as indicated by high true positive rates in their confusion matrices and area under the ROC curve values exceeding 70%. Feature importance analysis confirmed the influential role of the partner's drinking habits and other socio-demographic factors in predicting IPV. To further enhance interpretability, SHAP and LIME were employed. SHAP summary plots consistently highlighted variables such as “Partner’s Drinking Habit,” “Region,” “Age,” and “IPV History” as the most influential features across tree-based models. LIME provided instance-level explanations, reinforcing the critical role of specific socio-demographic attributes in individual predictions.

The health care providers, legal practitioners, and policymakers can identify at-risk groups and make informed decisions for early intervention and legal redress based on identified key predictors of IPV. Moreover, women with a prior history of IPV or limited autonomy in household decision-making could be identified to benefit from targeted support programs.

While this research represents a pioneering effort in applying machine learning to the Ghana 2022 DHS dataset for IPV prediction, it is important to acknowledge its limitations. Future studies could explore additional machine learning models, apply ensemble methods to enhance prediction accuracy, and adopt cross-validation strategies for more robust model comparison. Further work can also investigate IPV prediction using DHS datasets from other countries to enable cross-national comparisons and uncover broader patterns. Expanding the dataset to include longitudinal or clinical data would support the development of temporal models for predicting IPV recurrence over time. Moreover, integrating the proposed framework into real-time surveillance and decision support systems could provide early warnings and enable proactive interventions.

Finally, this research framework can be adapted to other socio-health challenges, such as child abuse, reproductive health, and gender-based violence in various regions. In doing so, it can contribute meaningfully to advancing equitable, data-driven public health strategies.

## Acknowledgements

The authors wish to acknowledge the funding support by the National Research Foundation of South Africa (Reference Number: PSTD230503101493).

The authors acknowledge the Ghana Statistical Service and ICF for providing the data through the DHS program.

The authors also wish to acknowledge the ICF for their consent and approval for the use of the GHDHS dataset for this research (AuthLetter_207523)

## Author contributions

**Abiodun M. Ikotun**: Writing – review & editing, Writing – original draft, Visualization, Validation, Investigation, Data curation, Conceptualization. **Faustin Habyarimana**: Writing – review & editing, Conceptualization, Supervision, Software, Resources. **Absalom E. Ezugwu**: Writing – review & editing, Writing – original draft, Visualization, Validation, Supervision, Software, Resources, Methodology, Investigation, Data curation, Conceptualization.

## Funding

This study was funded by the National Research Foundation of South Africa (Reference Number PSTD230503101493).

## Declarations of competing interests

The authors declare that they have no competing interests.

## Data availability

The data supporting the findings of the article are available in the DHS database at www.dhsprogram.com. The ICF consented and granted the approval of the use of the GHDHS dataset for this research (AuthLetter_207523)

## Ethical approval

Ethics approval and consent to participate Ethics review and participant agreements were not required because the study was a secondary data analysis of publicly accessible survey data from the GHANA DHS program. It was possible to download and use the requested DHS Program and the data from http://www.dhsprogram.com. The dataset files do not contain names for specific household addresses.

## Code availability

All code used in this study is available at https://github.com/BiodunIkotun/IPV-Code

## Declaration of Generative AI and AI-Assisted Technologies in the Writing Process

While preparing this work, the author utilized AI-assisted tools such as ChatGPT and Grammarly to enhance English language accuracy, including spelling, grammar, and punctuation. To ensure accuracy and originality, the authors thoroughly reviewed, revised, and edited the content generated or corrected by these tools. The author accepts full responsibility for the originality of the final content of this publication.

## Figure Legends

**Fig. 1.** presents the conceptual framework for predicting intimate partner violence (IPV). It outlines the sequential stages involved in analyzing the 2022 GHDHS dataset using a machine learning approach. Each stage is represented by a process box that briefly explains its core activities, with directional arrows indicating the flow from data collection to the final stage of model prediction.

**Fig 2.** Display a bar chart illustrating the experiences of ever-married women with regard to intimate partner violence (IPV). Out of the total respondents, 3,140 ever-married women reported never experiencing IPV, while 1,779 confirmed that they had been subjected to violence by their intimate partners.

**Fig. 3.** presents the clustered bar chart for performance comparison for the eight models. The y-axis represents the score for each metric, while the models are represented on the x-axis. The four metrics are presented as coloured clustered bars showing each model's metric score for accuracy, precision, recall and f1-score.

**Fig 4.** presents the confusion matrices for the eight machine learning models, each clearly labeled with its respective model name. In each plot, the y-axis represents the true labels, while the x-axis denotes the predicted labels. The matrix is divided into four quadrants, labeled clockwise as ‘10’, ‘11’, ‘01’, and ‘00’. Here, ‘10’ represents the percentage of true labels incorrectly classified as false (false negatives), ‘11’ indicates the percentage of true labels correctly classified as true (true positives), ‘01’ shows the percentage of false labels incorrectly classified as true (false positives), and ‘00’ corresponds to the percentage of false labels correctly classified as false (true negatives).

**Fig. 5.** displays the Receiver Operating Characteristic (ROC) curve, illustrating the Area Under the Curve (AUC) for each of the eight models, represented by different colors. The x-axis represents the false positive rate, while the y-axis denotes the true positive rate.

**Fig. 6**. illustrates a horizontal bar chart ranking the importance of features used in predicting intimate partner violence (IPV) with the Random Forest model. The features are arranged in descending order of importance, with the respondent's region identified as the most influential predictor of IPV, while residence type is shown as the least influential.

**Fig. 7**. presents a horizontal bar chart ranking the importance of features used in predicting intimate partner violence (IPV) with the Decision Tree model. The features are ordered in descending importance, with the respondent's age emerging as the most influential factor, while home ownership type ranks as the least significant predictor.

**Fig. 8**. presents a horizontal bar chart ranking the importance of features used in predicting intimate partner violence (IPV) with the XGBoost model. The features are arranged in descending order of importance, with the partner’s drinking habits identified as the most significant predictor of IPV, while the respondent’s earnings appear as the least influential feature.

**Fig. 9.** is a horizontal bar chart displaying the ranked importance of features used in predicting intimate partner violence (IPV) with the LightGBM model. The features are shown in descending order of importance, with the respondent’s region identified as the most influential factor, while the respondent’s earnings are the least significant predictor.

**Fig. 10.** is a horizontal bar chart showing the ranked importance of features used in predicting intimate partner violence (IPV) with the CatBoost model. The features are arranged in descending order of importance, with the respondent’s region emerging as the most influential predictor, while residence type is the least significant feature.

**Fig. 11.** presents the coefficient plot derived from the Logistic Regression model, illustrating the influence of each feature on the model’s prediction of IPV. The X-axis displays the coefficient values, while the Y-axis lists the corresponding features. Each bar reflects both the magnitude and direction of the feature’s impact on the predicted outcome. Positive coefficients indicate that a feature increases the likelihood of IPV, whereas negative coefficients suggest a decrease in likelihood. Notably, the partner’s drinking habit emerges as a strong positive predictor, significantly increasing the probability of IPV occurrence.

**Fig. 12.** illustrates the LIME explanation for the ANN model applied to a specific instance of IPV prediction. In this case, the model predicts a 100% probability that the respondent is experiencing intimate partner violence. Key contributing features to this prediction include the respondent’s earnings, history of IPV, wealth index, and decision-making regarding purchases.

**Fig. 13.** presents the LIME explanation for the CatBoost model on a specific instance of IPV prediction. The model assigns a 99% probability that the respondent is experiencing intimate partner violence. Contributing factors influencing this prediction include the respondent’s earnings, decision-making regarding visitation, education level, home ownership, contraceptive use, and the partner’s drinking habit.

**Fig. 14.** shows the LIME explainability for the DT model for an instance of IPV prediction. The sample’s percentage probability confidence of experiencing IPV from this figure is 100% with respondents’ earning, education level, health care, contraceptive use, Partner’s education level, region, wealth index and age playing contributory roles in this percentage probability.

**Fig. 15.** illustrates the LIME explainability for the KNN model for an instance of IPV prediction.The sample’s percentage probability confidence of experiencing IPV from this figure is 100% with respondents’ earning, IPV history, sex of household head, visitation decision, and Partner’s education level playing a contributory role in this percentage probability.

**Fig. 16.** presents the LIME explainability for the LightGBM model for an instance of IPV prediction. The sample’s percentage probability confidence of experiencing IPV from this figure is 88% with visitation decision, respondent’s education, respondent’s earnings, Partner’s education level, home ownership and partner’s drinking habit playing a contributory role in this percentage probability.

**Fig. 17.** shows the LIME explainability for the LR model for an instance of IPV prediction. The sample’s percentage probability confidence of experiencing IPV from this figure is 63%, with IPV history, respondents' earnings, visitation decisions, age, and wealth index contributing to this percentage probability.

**Fig. 18.** is the LIME explainability for the RF model for an instance IPV prediction. The sample’s percentage probability confidence of experiencing IPV from this figure is 83% with respondents’ earning, partner’s education level, visitation, education level, home ownership, health care, wealth index, region and age playing contributory roles in this percentage probability.

**Fig. 19.** presents the LIME explainability for the XGBoost model for an instance of IPV prediction. The sample’s percentage probability confidence of experiencing IPV from this figure is 99% with respondents’ earning, visitation decision, education level, home ownership, contraceptive use, and Partner’s drinking playing contributory roles in this percentage probability.

**Fig. 20.** illustrates the SHAP explainability for the CatBoost model, showing the features arranged in the order of importance and the SHAP value representing the impact of the feature on the model is presented on the x-axis. Partner’s drinking habit, respondent’s age and region impact the IPV prediction most.

**Fig. 21.** shows the SHAP explainability for the LightGBM model, showing the features arranged in the order of importance. The SHAP value representing the impact of the feature on the model is presented on the x-axis. Partner’s drinking habit, the region and IPV history impact the IPV prediction most.

**Fig. 22.** presents the SHAP explainability for the XGBoost model, showing the features arranged in the order of importance. The SHAP value representing the impact of the feature on the model is presented on the x-axis. Partner’s drinking habit, region and IPV history have the most impact on the IPV prediction.

**Table 1** describes the independent features used in the study for predicting IPV. It includes the feature name, characteristics in the form of the data type, and the feature description.

**Table 2** presents the optimal hyperparameters used for the eight machine learning models to achieve their best recorded performance. These parameters were determined through extensive experimental trials and iterative tuning.

**Table 3** presents the records of ever-married women involved in the survey for intimate partner violence. It shows the number of women who answered in the affirmative or otherwise concerning their experiences in relation to IPV with reference to the various demographic factors selected for the study.

**Table 4** presents the results of the $\chi^2$ test conducted on the dataset to show the relationships between the dependent and independent variables. It shows the statistical significance of the features in relation to intimate partner violence. A p-value that falls below 5% significance level is statistically significant.

**Table 5** displays the performance evaluation result for the machine learning models in terms of their accuracy, precision, recall and F1 scores. The accuracy gives the ratio of the correctly predicted instances to the total instances in the dataset, precision measures the number of correct positive predictions, recall states the number of actual positive cases correctly predicted, and the F1 score gives the harmonic mean of precision and recall for addressing the imbalance between the two metrics.